%% file: arxiv.tex
\documentclass{article}

\PassOptionsToPackage{numbers, compress}{natbib}

\usepackage[main, final]{neurips_2026}

\usepackage{subcaption}
\usepackage{float}
\usepackage{graphicx}
\usepackage{adjustbox} 
\usepackage{wrapfig} 
\usepackage[utf8]{inputenc} 
\usepackage[T1]{fontenc}    
\usepackage{hyperref}       
\usepackage{url}            
\usepackage{booktabs}       
\usepackage{amsfonts}       
\usepackage{nicefrac}       
\usepackage{microtype}      
\usepackage{xcolor}         
\usepackage{amsthm}
\usepackage{tabularx}
\usepackage{arydshln}
\usepackage{wrapfig}
\usepackage{booktabs}
\usepackage{makecell}
\usepackage{graphicx}
\usepackage{tabularx}

\usepackage{amsmath}
\usepackage[capitalize]{cleveref}
\crefname{section}{Sec.}{Secs.}
\Crefname{section}{Section}{Sections}
\Crefname{table}{Table}{Tables}
\crefname{table}{Tab.}{Tabs.}

\usepackage{epsfig}
\usepackage{multirow}
\usepackage{makecell}
\usepackage{cellspace}
\usepackage{color}
\usepackage{enumitem}
\usepackage{array}
\usepackage{algorithm}
\usepackage{algpseudocode}
\algrenewcommand\algorithmicrequire{\textbf{Inputs:}}
\algrenewcommand\algorithmicensure{\textbf{Outputs:}}
\usepackage[symbol]{footmisc}
\usepackage[accsupp]{axessibility}
\algrenewcommand\algorithmicindent{0.75em}

\setlist[itemize]{leftmargin=*}

\def\ref#1{(\ref{eq:#1})}

\def\ref#1{(\ref{eq:#1})}

\def\xcomment#1{\textcolor[rgb]{.3,.3,.1}{\text{$/\!\!/$ {\em #1}}}}
\def\comment#1{\kern-1cm\xcomment{#1}}
\def\eqcomment#1{\kern-1cm\xcomment{#1}}

\def\norm#1{\left\lVert#1\right\rVert}

\def\l2#1{\norm{#1}_2}

\usepackage{xcolor}
\definecolor{cvprblue}{rgb}{0.21,0.49,0.74}

\hypersetup{
    colorlinks=true,
    linkcolor=black,
    citecolor=black,
    urlcolor=cvprblue
}

\newcommand{\oursTab}{{Ours}}
\newcommand{\oursAbbrv}{{CheF}}

\title{Chebyshev Differential Flows for Shape Matching and Interpolation with Endpoint Guidance}

\author{%
  \normalfont
  \begin{tabular}{@{}c@{\hspace{1.5em}}c@{\hspace{1.5em}}c@{}}
    \textbf{Jiin Im} &
    \textbf{Sisung Liu} &
    \textbf{Je Hyeong Hong}\textsuperscript{\(\dagger\)} \\
    Hanyang University & Hanyang University & Hanyang University \\
    \texttt{2oij11nn@gmail.com} &
    \texttt{liuss98@hanyang.ac.kr} &
    \texttt{jhh37@hanyang.ac.kr} \\[5pt]
    \multicolumn{3}{c}{\textsuperscript{\(\dagger\)}\,Corresponding author}
  \end{tabular}%
}

\input{math_commands}

\newtheorem{proposition}{Proposition}

\begin{document}
\maketitle

\vspace{-5mm}
\begin{figure}[htbp]
    \centering
    \includegraphics[width=0.95\linewidth]{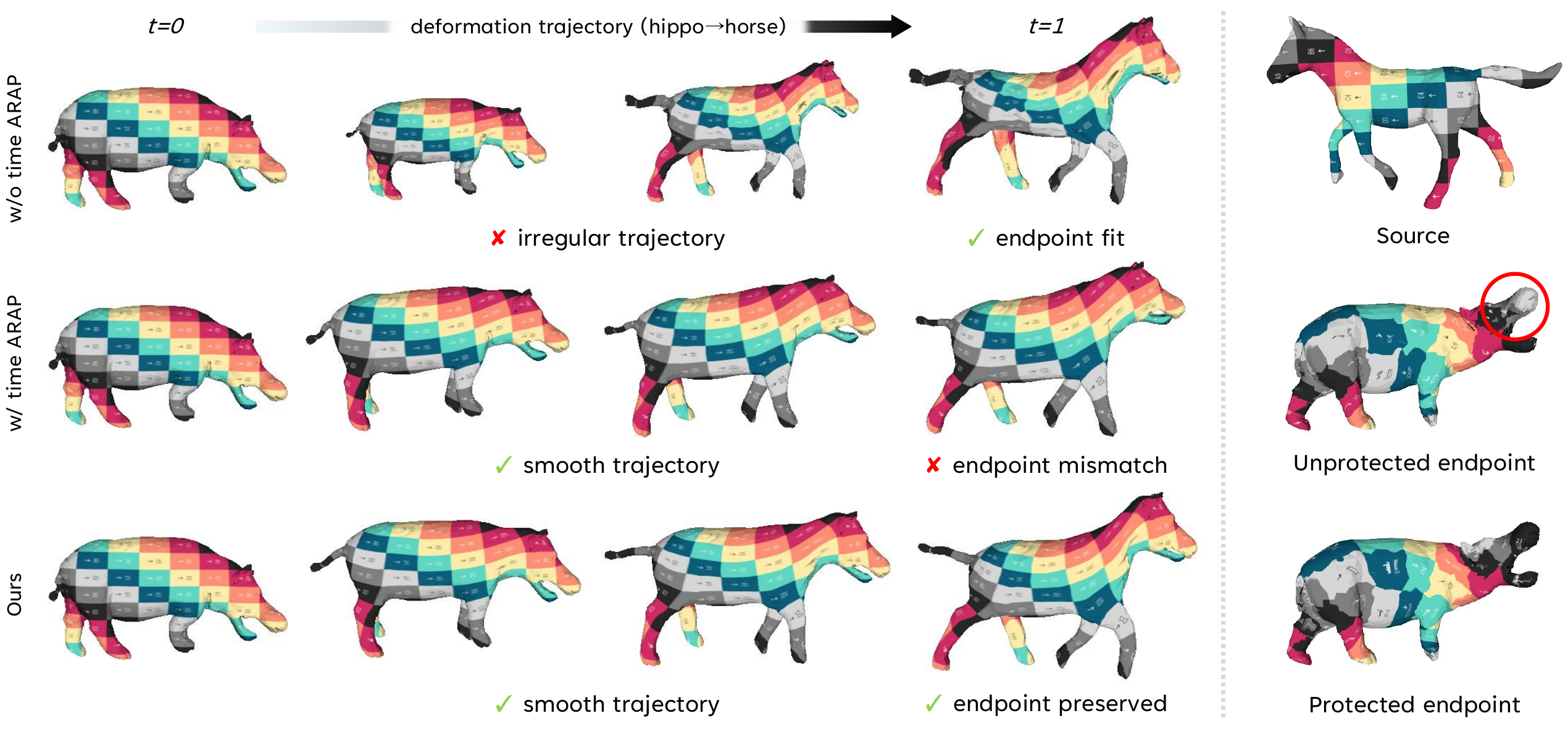}
    \caption{Given two endpoint shapes, CheF jointly estimates dense correspondence and continuous deformation trajectory. 
    Endpoint protection allows temporal regularization to smooth the trajectory while reducing interference with target alignment.}
    \label{fig:teaser}
\end{figure}

\begin{abstract}
When only endpoint shapes are observed, dense correspondence specifies where source points should arrive but leaves the intermediate trajectory underconstrained.
Temporal rigidity can guide this trajectory but can also interfere with endpoint fitting when reaching the target requires local stretch or shear.
To guide the trajectory while allowing the deformation required at the endpoint, we propose Chebyshev Differential Flows (CheF), an unsupervised framework for joint shape matching and interpolation.
Guided by a spectral correspondence estimate, CheF represents per-face Jacobian trajectories with low-order shifted Chebyshev polynomials.
The endpoint deformation depends only on the sum of the odd-order coefficients, so coefficient changes that preserve this sum can yield different interior paths.
To guide the choice among these paths, we introduce an endpoint-conditioned metric trend that regularizes how local stretch and shear evolve toward their predicted endpoint values.
Alternatively, for temporal as-rigid-as-possible (ARAP) regularization, we project the energy gradient onto the subspace of coefficient changes that preserve the odd-order sum.
CheF achieves competitive correspondence accuracy on near-isometric and non-isometric benchmarks and improves interpolation accuracy on sequences with ground-truth intermediate shapes.
Our ablation study shows that projecting the temporal ARAP gradient reduces endpoint drift under an isolated update and improves correspondence accuracy over unprojected ARAP.
CheF is publicly available at \url{https://github.com/SpatialAILab/chef}.
\end{abstract}

\section{Introduction}
\label{sec:intro}

Estimating relationships between 3D shapes is a fundamental problem in computer vision and graphics, with applications in shape modeling~\cite{loper2015smpl}, animation~\cite{lewis2000pose}, editing~\cite{huang2010interactive} and deformation-aware generation~\cite{muralikrishnan2022glass}.
Joint shape matching and interpolation aim to find both a dense endpoint correspondence and a deformation path describing how the source evolves into the target.
These tasks are coupled, as correspondence constrains the deformation endpoint and a plausible trajectory can help disambiguate the map.
However, in many practical settings only endpoint shapes are available during training, without ground-truth correspondences or intermediate states.
Even if the endpoint correspondence were known, it would specify where source points should arrive but leave the intermediate trajectory underconstrained.

Recent unsupervised methods~\cite{eisenberger2021neuromorph,cao2024spectral} address this setting by learning correspondence and deformation jointly.
In particular, Spectral Meets Spatial (SMS) combines spectral correspondence estimation with a time-conditioned spatial deformation model to handle both pose and shape changes.
To guide the predicted vertex displacements over time, recent work applies as-rigid-as-possible (ARAP) regularization between consecutive trajectory states.
Local rigidity provides a useful prior for near-isometric motion, where deformation is largely explained by changes in pose.
For non-isometric shape pairs, however, reaching the target may require local stretch or shear that this prior penalizes.
Because the prior also acts on the final transition to the target, regularizing the trajectory can interfere with endpoint fitting, as illustrated in Fig.~\ref{fig:teaser}.

To address this problem, we propose \emph{Chebyshev Differential Flows} (CheF), an unsupervised framework for joint dense shape matching and continuous shape interpolation from endpoint shape pairs.
Guided by a spectral correspondence estimate, CheF represents per-face Jacobian trajectories with low-order shifted Chebyshev polynomials.
This representation makes explicit which changes to the coefficients can reshape the interior path while preserving the endpoint deformation.
To guide the choice among these paths, we introduce an endpoint-conditioned metric trend that regularizes how local stretch and shear evolve toward their predicted endpoint values.
When temporal ARAP serves as the trajectory prior instead, we project its gradient onto endpoint-preserving coefficient directions to limit its direct influence on endpoint fitting.

CheF achieves competitive correspondence accuracy on near-isometric and non-isometric benchmarks and improves interpolation accuracy on sequences with ground-truth intermediate shapes.
Our ablation study shows that projecting the gradient improves correspondence accuracy over unprojected ARAP.
In summary, our contributions are (i) an endpoint-guided Jacobian flow formulation for joint shape matching and interpolation, (ii) a shifted Chebyshev representation that identifies endpoint-preserving changes to the trajectory and (iii) two approaches to trajectory regularization using an endpoint-conditioned metric trend or an endpoint-null projection for temporal ARAP.

\section{Related work}
\label{sec:related_work}

\subsection{Shape matching}

Dense shape matching seeks pointwise correspondences between 3D shapes.
Classical methods enforce geometric consistency through combinatorial optimization or non-rigid registration~\citep{windheuser2011geometrically,bernard2020mina}, often requiring iterative optimization over spatial correspondences or deformations.
Functional maps~\citep{ovsjanikov2012functional} provide a compact spectral representation by encoding correspondence as a linear operator in Laplace--Beltrami eigenbases.
This formulation supports efficient map refinement~\citep{ren2018continuous,Melzi2019ZoomOut} and learning with geometric structural constraints~\citep{donati2020deep,cao2023unsupervised}.
Recent approaches improve matching by enriching spectral representations or incorporating spatial and deformation consistency~\citep{bastian2024hybrid,cao2024synchronous,xia2026pdcmatch}.
A complementary direction recovers correspondence by deforming a source shape toward a target~\citep{groueix2018coded}.
These approaches primarily focus on endpoint correspondence, whereas our work jointly estimates correspondence and a continuous deformation trajectory between the shapes. 

\subsection{Shape deformation and interpolation}

Shape interpolation constructs a deformation path between endpoint shapes whose intermediate states are not uniquely determined.
Classical formulations select a path through geometric distortion or shape-space objectives~\citep{brandt2016geometric,heeren2012time,wirth2011continuum}.
Local rigidity provides another common prior for interpolation and surface deformation~\citep{alexa2000rigid,sorkine2007rigid,botsch2006primo}, while constrained deformation flows incorporate geometric or physical structure into the motion~\citep{charpiat2007generalized,eckstein2007generalized,eisenberger2020hamiltonian}.

Neural Jacobian Fields~\citep{aigerman2022neural} represent deformation through per-face Jacobians and recover vertex positions through Poisson reconstruction.
This representation supports correspondence refinement~\citep{sundararaman2024deformation}, semantic-guided registration~\citep{liu2025stable} and localized deformation control~\citep{besnier2026pandas}.
Other neural approaches model continuous surface evolution through space-time implicit fields~\citep{novello2023neural} or implicit surfaces coupled with velocity fields~\citep{sang2025implicit}.
4Deform~\citep{sang20254deform} extends neural interpolation to partial and non-isometric shapes.
In our work, a shifted Chebyshev expansion represents each per-face Jacobian trajectory and makes explicit which coefficient changes preserve the endpoint deformation.

\subsection{Joint correspondence and interpolation}

Joint approaches exploit the mutual dependence between correspondence and deformation.
NeuroMorph~\citep{eisenberger2021neuromorph} jointly learns correspondence and vertex deformation without supervision using geodesic-distance preservation and ARAP regularization.
Spectral Meets Spatial~\citep{cao2024spectral} combines functional-map regularization with a time-conditioned vertex displacement model to learn spectral correspondence and spatial interpolation.
ARC-Flow~\citep{hartshorne2025arcflow} jointly addresses matching and interpolation through smooth time-varying flow fields with geometric and physical constraints.
It additionally uses a source skeleton to guide articulated deformation and resolve correspondence ambiguities.

For joint matching and interpolation, \oursAbbrv~introduces an endpoint-conditioned metric trend that guides local stretch and shear along the trajectory.
Alternatively, when adopting a temporal ARAP prior as in recent joint methods~\citep{eisenberger2021neuromorph,cao2024spectral}, we project its gradient onto endpoint-preserving coefficient directions to limit its direct influence on endpoint fitting.

\section{Method}
\label{sec:method}

Let $\mathcal{X}=(V_\mathcal{X},F_\mathcal{X})$ and $\mathcal{Y}=(V_\mathcal{Y},F_\mathcal{Y})$ denote the source and target triangle meshes.
The matrices $V_\mathcal{X}\in\mathbb{R}^{n_\mathcal{X}\times3}$ and $V_\mathcal{Y}\in\mathbb{R}^{n_\mathcal{Y}\times3}$ contain the vertex coordinates and each face in $F_\mathcal{X}$ or $F_\mathcal{Y}$ is given by a triple of vertex indices.
We estimate a dense endpoint correspondence and a continuous trajectory $V(t)\in\mathbb{R}^{n_\mathcal{X}\times3}$ on the source topology for $t\in[0,1]$.
The trajectory starts at $V(0)=V_\mathcal{X}$ and we fit $V(1)$ to the target through the predicted correspondence.

\begin{figure}[t]
    \centering
    \includegraphics[width=\linewidth]{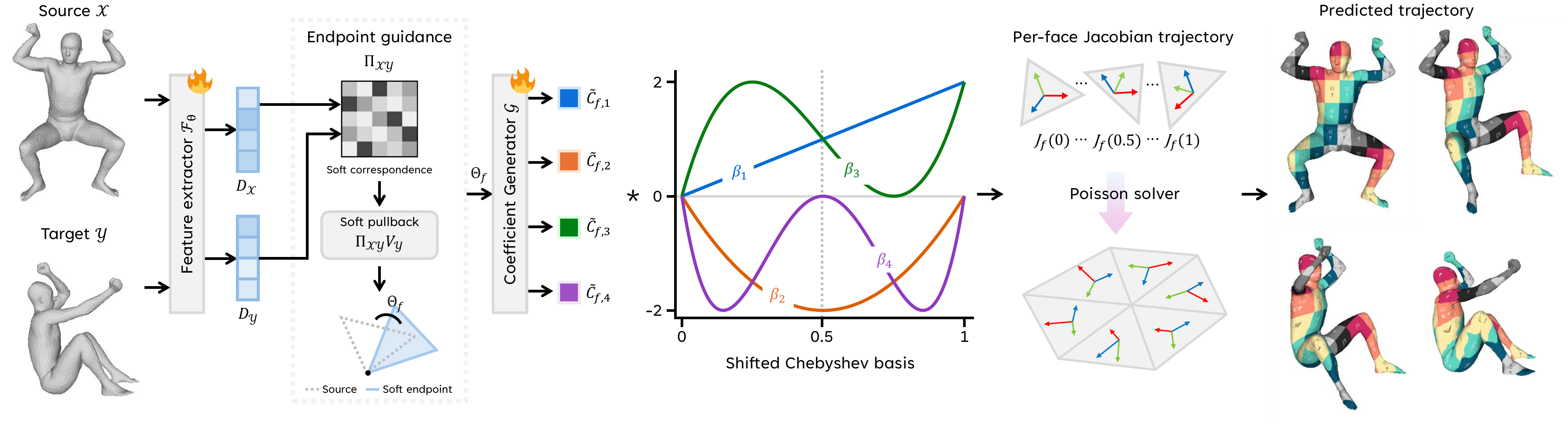}
    \caption{Main pipeline of \oursAbbrv.
    We estimate soft correspondence using a shared feature extractor and pull the target onto the source topology to obtain a deformation cue for each face.
    From these cues, the coefficient generator predicts one set of Chebyshev coefficients per face, which we combine with the shifted basis functions to evaluate the Jacobian field at any queried time $t$.
    A differentiable Poisson solver integrates this field to reconstruct the mesh $V(t)$.}
    \label{fig:main_pipeline}
\end{figure}

The endpoint map constrains where source vertices should arrive but leaves the evolution of local deformation underconstrained.
As shown in Fig.~\ref{fig:main_pipeline}, \oursAbbrv~first estimates a soft endpoint map with a spectral branch.
Multiplying this map by the target vertex coordinates yields a soft target embedding on the source topology, from which we compute a local deformation operator for each face.
A coefficient generator maps these operators to Chebyshev coefficients that define continuous per-face Jacobian trajectories.
A differentiable Poisson solver integrates the predicted Jacobians to recover vertex positions at any queried time.
We guide the intermediate deformation with an endpoint-conditioned metric trend or, when adopting temporal ARAP as the prior, project its gradient onto coefficient directions that preserve the endpoint deformation.

\subsection{Soft endpoint map and local deformation operator}
\label{subsec:endpoint_cue}

Following~\cite{cao2024spectral}, we predict a row-stochastic soft endpoint map $\Pi_{\mathcal{X}\mathcal{Y}}$ from source to target.
Each row represents a probability distribution over target vertices for a given source vertex.
A Siamese DiffusionNet $\mathcal{F}_\theta$~\cite{sharp2022diffusionnet} extracts descriptors $D_\mathcal{X}$ and $D_\mathcal{Y}$ from the two meshes.
With temperature $\tau$, we compute $\Pi_{\mathcal{X}\mathcal{Y}}=\operatorname{softmax}_{\mathrm{row}}(D_\mathcal{X}D_\mathcal{Y}^{\top}/\tau)$.
The same descriptors enter a bidirectional functional-map solver that uses descriptor preservation and Laplacian commutativity.
We train the spectral branch with structural and coupling losses and denote their combined objective by $\mathcal{L}_{\mathrm{spectral}}$ (Appendix~\ref{app:functional_map}).

The soft map induces a target embedding on the source topology, $V_{\mathcal{X}\mathcal{Y}}=\Pi_{\mathcal{X}\mathcal{Y}}V_\mathcal{Y}$.
Its $i$-th row is the expected target position of source vertex $\mathbf{x}_i$.
For a face $f=(i,j,k)$ with vertex positions $\mathbf{v}_i,\mathbf{v}_j,\mathbf{v}_k$ and face normal $\mathbf{n}_f$, we construct the translation-invariant local frame $E_f=[\,\mathbf{v}_j-\mathbf{v}_i,\;\mathbf{v}_k-\mathbf{v}_i,\;\mathbf{n}_f\,]\in\mathbb{R}^{3\times3}$.
Let $E_{\mathcal{X},f}$ and $E_{\mathcal{X}\mathcal{Y},f}$ denote the frames computed from $V_\mathcal{X}$ and $V_{\mathcal{X}\mathcal{Y}}$, respectively.
We define the local endpoint deformation operator as $\Theta_f=E_{\mathcal{X}\mathcal{Y},f}E_{\mathcal{X},f}^{-1}$.
It maps the source frame to the target frame, $\Theta_f E_{\mathcal{X},f}=E_{\mathcal{X}\mathcal{Y},f}$ and provides the input to the coefficient generator.

\subsection{Chebyshev Jacobian trajectory}
\label{subsec:continuous_interpolation}

Following Neural Jacobian Fields~\cite{aigerman2022neural}, we represent local deformation through per-face Jacobians.
To describe how the deformation evolves between the endpoint shapes, we model the Jacobian of each face $f$ as a function of time, $J_f(t)$.
A single set of coefficients defines this trajectory through a low-order shifted Chebyshev expansion.

The coefficient generator $\mathcal{G}$ maps the endpoint deformation cue $\Theta_f$ to $M$ ambient coefficient matrices $\tilde C_{f,m}\in\mathbb{R}^{3\times3}$, with $\{\tilde C_{f,m}\}_{m=1}^{M}=\mathcal{G}(\Theta_f)$.
Let $T_m$ denote the $m$-th Chebyshev polynomial of the first kind.
We define the ambient deformation trajectory and its shifted basis functions by
\begin{equation}
    \tilde P_f(t)=I_3+\sum_{m=1}^{M}\tilde C_{f,m}\,\beta_m(t),
    \qquad
    \beta_m(t)=T_m(2t-1)-(-1)^m.
    \label{eq:ambient_cheb}
\end{equation}
The predicted coefficients allow this trajectory to be evaluated at any $t\in[0,1]$.
Let $B_f\in\mathbb{R}^{3\times2}$ denote the source face tangent basis.
Restricting the ambient transformation to this basis gives $J_f(t)=\tilde P_f(t)B_f\in\mathbb{R}^{3\times2}$.
Since $\beta_m(0)=0$ for every $m$, the representation satisfies $\tilde P_f(0)=I_3$ and $J_f(0)=B_f$.

\paragraph{Poisson integration.}
\label{subsec:poisson_integration}
At time $t$, the predicted Jacobians $J_f(t)$ may be incompatible across adjacent faces.
We therefore recover the vertex positions $V(t)$ by fitting the face Jacobians of a single mesh to the predicted field via Poisson reconstruction~\cite{aigerman2022neural,sundararaman2024deformation,liu2025stable,gao2023textdeformer}.
For each source face $f$, let $A_f$ denote its area and $\nabla_f\in\mathbb{R}^{2\times n_\mathcal{X}}$ its discrete gradient operator in the tangent basis $B_f$.
For vertex positions arranged as columns of $Z\in\mathbb{R}^{3\times n_\mathcal{X}}$, the induced Jacobian on face $f$ is $Z\nabla_f^\top$.
We recover $V(t)$ by minimizing the area-weighted squared error between the induced and predicted Jacobians,
\begin{equation}
    V(t)^\top \in \arg\min_Z
    \sum_{f\in F_\mathcal{X}} A_f
    \left\|Z\nabla_f^\top-J_f(t)\right\|_F^2.
    \label{eq:poisson_method}
\end{equation}
We fix the global translation by centering the reconstructed vertices using the same convention as for the source mesh.
Since the Poisson system depends only on the source mesh through its cotangent Laplacian, we reuse the same factorization for all queried times.

\paragraph{Endpoint dependence of the trajectory.}
The shifted basis in Eq.~\ref{eq:ambient_cheb} makes explicit which coefficient changes preserve the endpoint deformation.
Let $\mathcal{O}$ denote the set of odd indices in $\{1,\ldots,M\}$.

\begin{proposition}[Chebyshev endpoint structure]
\label{prop:method_oddeven}
At the target endpoint, the ambient deformation is
\[
    \tilde P_f(1)=I_3+2\sum_{m\in\mathcal{O}}\tilde C_{f,m}.
\]
All even-order modes vanish at both endpoints.
\end{proposition}

\begin{wrapfigure}{r}{0.5\linewidth}
    \vspace{-15pt}
    \centering
    \includegraphics[width=\linewidth]{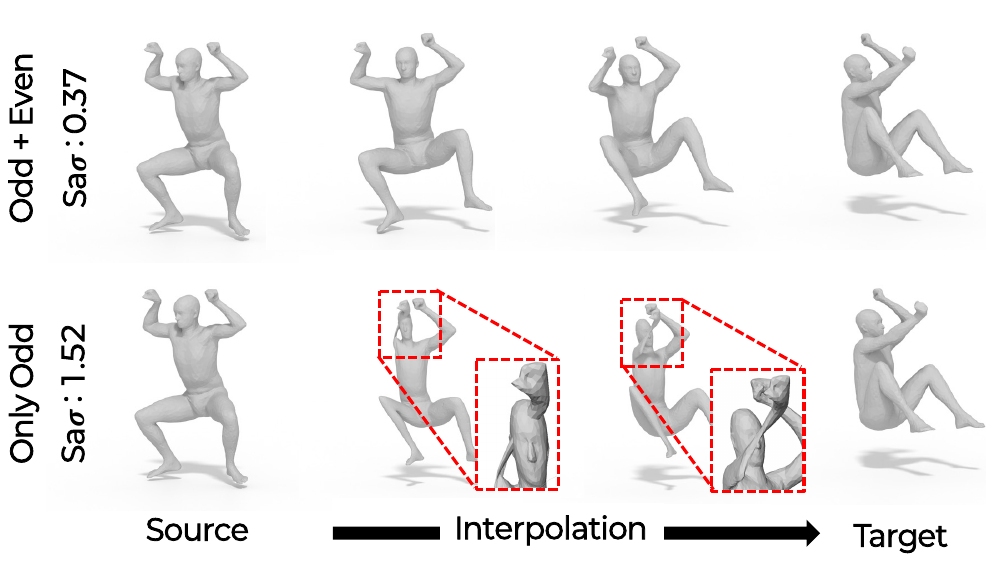}
    \caption{Effect of even-order modes. Removing the even-order modes (\emph{Only Odd}) preserves the endpoints but degrades the intermediate geometry.}
    \label{fig:odd_even}
    \vspace{-5pt}
\end{wrapfigure}

The endpoint formula follows from $\beta_m(1)=1-(-1)^m$, which equals $2$ for odd $m$ and $0$ for even $m$.
A coefficient perturbation therefore preserves $\tilde P_f(1)$ if and only if $\sum_{m\in\mathcal{O}}\delta\tilde C_{f,m}=0$.
These endpoint-null directions include all even-mode perturbations and any odd-mode perturbations that cancel in the sum.
For example, equal and opposite changes to $\tilde C_{f,1}$ and $\tilde C_{f,3}$ can reshape the interior path while preserving the endpoint.
Fig.~\ref{fig:odd_even} shows how the learned even-order modes contribute to the intermediate geometry.

\subsection{Endpoint-conditioned metric trend}
\label{subsec:trend_regularization}

Endpoint fitting alone leaves the evolution of local stretch and shear between the endpoints underconstrained.
To guide this evolution, we introduce a trend loss on the induced ambient metric $\tilde G_f(t)=\tilde P_f(t)^\top\tilde P_f(t)$, which factors out local rotation.
At the source, $\tilde G_f(0)=I_3$, while the predicted endpoint metric $\tilde G_f(1)$ captures the local stretch and shear needed to fit the target.
We linearly interpolate between these metrics to define a reference path $L_f(t)$ and measure the deviation of the predicted metric from this path by the residual $R_f(t)$,
\begin{equation}
    L_f(t)=(1-t)I_3+t\tilde G_f(1),
    \qquad
    R_f(t)=\tilde G_f(t)-L_f(t).
    \label{eq:metric_path_residual_method}
\end{equation}

Since the reference path agrees with the predicted metric at both endpoints, $R_f(0)=R_f(1)=0$.
To penalize deviations along the interior path, we integrate the squared residual over time and weight each face by its source area $A_f$,
\begin{equation}
    \mathcal{L}_{\mathrm{trend}}
    =
    \frac{1}{\sum_f A_f}
    \sum_{f\in F_\mathcal{X}} A_f
    \int_0^1 \|R_f(t)\|_F^2\,dt.
    \label{eq:metric_trend_loss_method}
\end{equation}
For a Chebyshev expansion of order $M$, Gauss--Legendre quadrature evaluates the integral exactly with $Q\ge 2M+1$ nodes (Proposition~\ref{prop:method_metric_trend_exact}).
We optimize the trend loss jointly with the endpoint losses.

\subsection{Endpoint-null projection for temporal ARAP}
\label{subsec:endpoint_protected_regularization}

The metric trend guides intermediate deformation through a reference path for local stretch and shear.
An alternative is to regularize the deformation between consecutive states with temporal ARAP, as in prior work~\citep{eisenberger2021neuromorph,cao2024spectral}.
We query the continuous trajectory at $K+1$ uniformly spaced times $t_k=k/K$ and denote the reconstructed vertices by $V_k=V(t_k)$.
The ARAP energy $E_{\mathrm{arap}}(V_k,V_{k+1})$ measures how closely local edge deformations between the two states can be explained by rotations.
For the source-to-target trajectory, the temporal ARAP loss is
$
    \mathcal{L}_{\mathrm{arap}}
    =
    \sum_{k=0}^{K-1} E_{\mathrm{arap}}(V_k,V_{k+1}).
    \label{eq:temporal_arap}
$

Because all states share the same Chebyshev coefficients, an update that reduces temporal ARAP can also change the endpoint deformation.
For a non-isometric target, this update may reduce the stretch or shear needed for endpoint fitting.
To remove its direct effect on the endpoint, we project the temporal ARAP gradient onto the endpoint-null coefficient subspace identified in Sec.~\ref{subsec:continuous_interpolation}.
Let $g_{f,m}:=\partial\mathcal{L}_{\mathrm{arap}}/\partial\tilde C_{f,m}$ denote the gradient with respect to the $m$-th coefficient of face $f$, and let $\bar g_f^{\mathrm{odd}}:=|\mathcal{O}|^{-1}\sum_{m\in\mathcal{O}}g_{f,m}$ denote its mean over the odd modes.

\begin{proposition}[Endpoint-null gradient projection]
\label{prop:endpoint_null_projection}
Under the standard product-space Frobenius inner product, the orthogonal projection of the temporal ARAP gradient onto the endpoint-null coefficient subspace is
$
    g_{f,m}^{\mathrm{null}}
    =
    g_{f,m}-\mathbf{1}_{\{m\in\mathcal{O}\}}\bar g_f^{\mathrm{odd}}.
$
\end{proposition}

The projection leaves all even-mode gradients unchanged and retains the differences among odd-mode gradients.
Since $\sum_{m\in\mathcal{O}}g_{f,m}^{\mathrm{null}}=0$, a direct coefficient step $\delta\tilde C_{f,m}=-\eta g_{f,m}^{\mathrm{null}}$ preserves $\tilde P_f(1)$ by Proposition~\ref{prop:method_oddeven}.
We apply this projection only to the gradient of $\mathcal{L}_{\mathrm{arap}}$ during backpropagation.
The coefficients are predicted by a shared generator, so an update to its parameters can still move the endpoint.
We examine the remaining endpoint drift and its relation to endpoint non-isometry in Sec.~\ref{subsec:endpoint_protection_analysis}.

\paragraph{Projection interpretation.}
With the endpoint held fixed, temporal ARAP regularizes how the required deformation is distributed across time.
Appendix~\ref{app:fixed_endpoint_arap} considers an isotropic quadratic model of incremental logarithmic strain under a fixed endpoint.
In this model, equal strain increments minimize the energy over uniformly spaced time steps.

\subsection{Training objective and inference}
\label{subsec:training_objective}

\paragraph{Training objective.}
Both settings share the spectral matching loss $\mathcal{L}_{\mathrm{spectral}}$ and train the interpolation branch with a loss $\mathcal{L}_{\mathrm{interp}}$.
The full objective is $\mathcal{L}=\mathcal{L}_{\mathrm{spectral}}+\mathcal{L}_{\mathrm{interp}}$.
In both settings, $\mathcal{L}_{\mathrm{interp}}$ includes an endpoint alignment loss $\mathcal{L}_{\mathrm{align}}$ that fits the reconstructed vertices $V(1)$ to the soft target embedding $V_{\mathcal{X}\mathcal{Y}}$.

\paragraph{Interpolation losses.}
For the metric trend in Sec.~\ref{subsec:trend_regularization}, we additionally fit each endpoint deformation $\tilde P_f(1)$ to its local cue $\Theta_f$ with a Jacobian fitting loss $\mathcal{L}_{\mathrm{jac}}$.
Since these endpoint deformations define the reference path for $\mathcal{L}_{\mathrm{trend}}$, we regularize them with $\mathcal{L}_{\mathrm{det}}$ and $\mathcal{L}_{\mathrm{smooth}}$.
The determinant loss penalizes deviations from unit determinant, and the smoothness loss discourages abrupt changes between adjacent faces.

For temporal ARAP, we combine $\mathcal{L}_{\mathrm{align}}$ with temporal ARAP and trajectory symmetry losses following prior work~\citep{cao2024spectral}.
All three losses are applied in both directions.
The ARAP loss $\mathcal{L}_{\mathrm{arap}}$ regularizes consecutive states along each trajectory, while $\mathcal{L}_{\mathrm{sym}}$ encourages the forward state at $t$ and the reverse state at $1-t$ to agree under the predicted correspondence.
We apply the projection in Sec.~\ref{subsec:endpoint_protected_regularization} only to the coefficient gradient of $\mathcal{L}_{\mathrm{arap}}$.
Appendix~\ref{app:interpolation_objectives} gives the full interpolation objective for each setting, including loss weights and gradient scaling.

\paragraph{Inference.}
Both settings follow the same inference procedure.
Given a shape pair, the network predicts the soft endpoint map and the Chebyshev coefficients.
At any queried time, we evaluate the per-face Jacobians and reconstruct the mesh by Poisson integration.
We recover the final correspondence from the reconstructed endpoint following Spectral Meets Spatial~\citep{cao2024spectral}.
Appendix~\ref{app:inference_recovery} provides the refinement and correspondence recovery details.

\section{Experimental results}
\label{sec:experiments}

\paragraph{Datasets.}
We evaluate matching on remeshed FAUST and SCAPE~\cite{bogo2014faust,anguelov2005scape,donati2020deep,ren2018continuous}, SHREC'19~\cite{melzi2019shrec}, SMAL~\cite{zuffi2017menagerie} and DT4D-H~\cite{magnet2022smooth}.
We follow the matching splits of~\cite{cao2023unsupervised}.
Models are trained on the corresponding dataset, except for SHREC'19, where we train on FAUST + SCAPE.
Training and test categories are disjoint for SMAL.
We evaluate interpolation on near-isometric sequences from DeformingThings4D~\cite{li20214dcomplete}.
Appendix~\ref{app:datasets_protocols} details the splits and pair construction.

\paragraph{Preprocessing.}
Meshes are centered and independently normalized to unit surface area.
Following~\cite{sang20254deform}, we use ULRSSM correspondences~\cite{cao2023unsupervised} for pair-specific orthogonal alignment.
Appendix~\ref{app:inference_recovery} describes test-time parameter refinement.

\paragraph{Evaluation protocols.}
For shape matching, we evaluate \oursAbbrv~with the endpoint-conditioned metric trend (\oursTab) and with projected temporal ARAP (\oursTab~+ ARAP).
For shape interpolation, we evaluate the metric trend variant under three protocols in Tab.~\ref{tab:interpolation}.
In (a), we evaluate joint matching and interpolation with predicted endpoint maps.
In (b), we train the interpolator with ground-truth (GT) endpoint maps and omit the spectral branch.
Both settings use disjoint training and test animations of \texttt{elephantLN0}.
In (c), we fit a randomly initialized interpolator to each pair from 19 fixed-connectivity sequences using GT endpoint maps.
We consider both short-term pairs between adjacent keyframes and long-term pairs spanning multiple keyframe intervals.
In all three settings, we additionally guide polar rotations along an endpoint-conditioned reference path on $\mathrm{SO}(3)$.
GT intermediate geometry is used only for evaluation.

\begin{table}[t]
\centering
\caption{
Shape matching results under near-isometric and non-isometric settings. 
We report normalized geodesic error ($\times 10^2$, lower is better).
$^\dagger$ denotes results reproduced using the official code.
Bold and underlined values indicate the best and second-best distinct results.
-- indicate unavailable results.
}
\vspace{2mm}
\label{tab:matching}
\begingroup
\fontsize{8}{9.5}\selectfont
\setlength{\tabcolsep}{4pt}
\renewcommand{\arraystretch}{1.05}

\begin{tabular}{@{}l@{\hspace{10pt}}lcccccc@{}}
\toprule
\multicolumn{2}{c}{}
& \multicolumn{3}{c}{Near-isometric}
& \multicolumn{3}{c}{Non-isometric} \\
\cmidrule(lr){3-5}
\cmidrule(lr){6-8}

\multicolumn{2}{c}{Train Dataset}
& FAUST
& SCAPE
& \makecell{FAUST +\\SCAPE}
& SMAL
& \multicolumn{2}{c}{DT4D-H} \\
\cmidrule(lr){3-3}
\cmidrule(lr){4-4}
\cmidrule(lr){5-5}
\cmidrule(lr){6-6}
\cmidrule(lr){7-8}

Category
& Method
& FAUST
& SCAPE
& SHREC'19
& SMAL
& \makecell{DT4D-H\\intra}
& \makecell{DT4D-H\\inter} \\
\midrule

\multirow{4}{*}{Axiomatic}
& BCICP~\citep{ren2018continuous}
& 6.1 & 11.0 & -- & -- & -- & -- \\
& ZoomOut~\citep{Melzi2019ZoomOut}
& 6.1 & 7.5 & -- & 38.4 & 4.0 & 29.0 \\
& Smooth Shells~\citep{eisenberger2020smoothshells}
& 2.5 & 4.7 & -- & 36.1 & 1.1 & 6.3 \\
& DiscreteOp~\citep{ren2021discrete}
& 5.6 & 13.1 & -- & 38.1 & 3.6 & 27.6 \\
\midrule

\multirow{2}{*}{Supervised}
& FMNet~\citep{litany2017deep}
& 11.0 & 17.0 & -- & 42.0 & 9.6 & 38.0 \\
& GeomFMaps~\citep{donati2020deep}
& 2.6 & 3.0 & 7.9 & 8.4 & 2.1 & 4.1 \\
\midrule

\multirow{14}{*}{Unsupervised}
& \multicolumn{7}{c}{\textit{Shape matching only}} \\

& WSupFMNet~\citep{sharma2020wsupfmnet}
& 3.8 & 4.4 & -- & 7.6 & 3.3 & 22.6 \\

& Deep Shells~\citep{eisenberger2020deepshells}
& 1.7 & 2.5 & 21.1 & 29.3 & 3.4 & 31.1 \\

& DUO-FMNet~\citep{Donati2022DUOFM}
& 2.5 & 2.6 & 6.4 & 6.7 & 2.6 & 15.8 \\

& AttnFMaps~\citep{li2022learning}
& 1.9 & 2.2 & 5.8 & 5.4 & 1.7 & 11.6 \\

& ULRSSM~\citep{cao2023unsupervised}
& 1.6 & \underline{1.9} & 4.6 & 3.9 & \textbf{0.9} & 4.1 \\

& HybridFMap~\citep{bastian2024hybrid}
& \underline{1.5} & \textbf{1.8} & 3.6 & \underline{3.3}
& \underline{1.0} & \underline{3.5} \\

& Synchronous Diffusion~\citep{cao2024synchronous}
& \underline{1.5} & \textbf{1.8} & 3.4 & 3.6 & \textbf{0.9} & 3.9 \\

& PDCMatch~\citep{xia2026pdcmatch}
& \underline{1.5} & \underline{1.9} & \textbf{3.2} & 4.0 & 1.5 & 4.0 \\

\addlinespace[2pt]
\cmidrule(lr){2-8}
& \multicolumn{7}{c}{\textit{Joint shape matching and interpolation}} \\

& NeuroMorph~\citep{eisenberger2021neuromorph}
& 2.3 & 5.6 & 8.5 & 5.9 & 14.4 & 25.3 \\

& Spectral Meets Spatial$^\dagger$~\citep{cao2024spectral}
& \textbf{1.4} & 2.0 & 3.8 & 3.7 & 1.3 & 3.7 \\

& \oursTab
& \textbf{1.4} & \textbf{1.8} & 3.6 & \underline{3.3}
& \textbf{0.9} & \textbf{3.4} \\

& \oursTab~+ ARAP
& \textbf{1.4} & \textbf{1.8} & \underline{3.3} & \textbf{2.6}
& \textbf{0.9} & \textbf{3.4} \\

\bottomrule
\end{tabular}
\endgroup
\end{table}

\paragraph{Metrics.}
We report mean normalized geodesic error for matching and endpoint accuracy.
For the SMAL ablations, we also report the normalized area under the PCK curve (AUC) over geodesic error thresholds in $[0, 0.1]$.
Local J measures the source area-weighted Frobenius RMSE of deformation matrices formed from face edges and unit normals against GT geometry.
J-velocity measures errors in the consecutive-frame differences of these matrices without time normalization.
We measure surface accuracy using normalized Chamfer (nCD) and Hausdorff (nHD) distances computed from 4,096 area-weighted samples per mesh.
We evaluate intermediate frames and their internal differences, averaging errors over time within each pair and then equally across pairs.
For J-velocity, we compute the temporal RMS instead of the mean.
Geometric ablations report surface-area standard deviation (SA$_\sigma$)~\cite{sang20254deform}, deformation distortion (Strain), mean minimum determinant (Det.) and the percentage of pairs with any face flip (Flip).
Surface distance definitions and normalization details are provided in the appendix.

\subsection{Shape matching results}
\label{subsec:matching_result}

\begin{wraptable}{r}{0.45\columnwidth}
    \centering
    \caption{
    Matching without rigid pre-alignment.
    Normalized geodesic error ($\times 10^2$) is reported.
    $^\dagger$ denotes results reproduced using the official code.
    }
    \label{tab:robustness}
    \fontsize{8}{9.5}\selectfont
    \setlength{\tabcolsep}{4pt}
    \renewcommand{\arraystretch}{1.05}
    \begin{adjustbox}{max width=\linewidth}
    \begin{tabular}{lcc}
        \toprule
        Method & SCAPE & SMAL \\
        \midrule
        Spectral Meets Spatial$^\dagger$~\cite{cao2024spectral}
        & 10.7 & 43.8 \\
        \oursTab
        & \textbf{1.9} & \textbf{5.1} \\
        \bottomrule
    \end{tabular}
    \end{adjustbox}
\end{wraptable}

\begin{figure}[b]
    \centering
    \includegraphics[width=\linewidth]{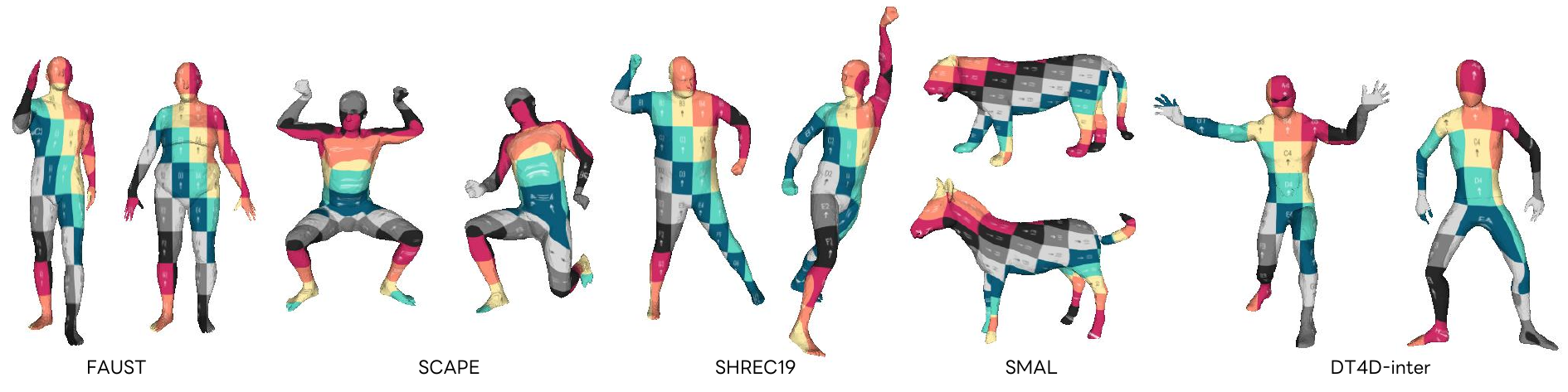}
    \caption{
    \textbf{Qualitative correspondence results.}
    Texture transfer visualizes the predicted dense correspondences across near-isometric and non-isometric benchmarks.
    }
    \label{fig:correspondence_quality}
\end{figure}

Tab.~\ref{tab:matching} compares both variants of \oursAbbrv~with dedicated shape matchers and methods for joint matching and interpolation.
Both variants match or improve upon the reproduced Spectral Meets Spatial baseline across all six benchmarks.
The metric trend variant achieves the lowest error on DT4D-H inter and matches the best reported results on FAUST, SCAPE and DT4D-H intra.
The projected ARAP variant yields lower errors on SHREC'19 (3.6 to 3.3) and SMAL (3.3 to 2.6), with the same reported errors on the remaining benchmarks.
It achieves the lowest error on SMAL and the second-lowest on SHREC'19.
Fig.~\ref{fig:correspondence_quality} shows qualitative results for the metric trend variant.

Tab.~\ref{tab:robustness} examines dependence on the pair-specific orthogonal alignment used in preprocessing.
Removing this alignment increases the geodesic error for both methods, but the increase is smaller for the metric trend variant on both SCAPE and SMAL.

\subsection{Shape interpolation results}
\label{subsec:interpolation_result}

\begin{wrapfigure}{r}{0.45\columnwidth}
    \centering
    \includegraphics[width=\linewidth]{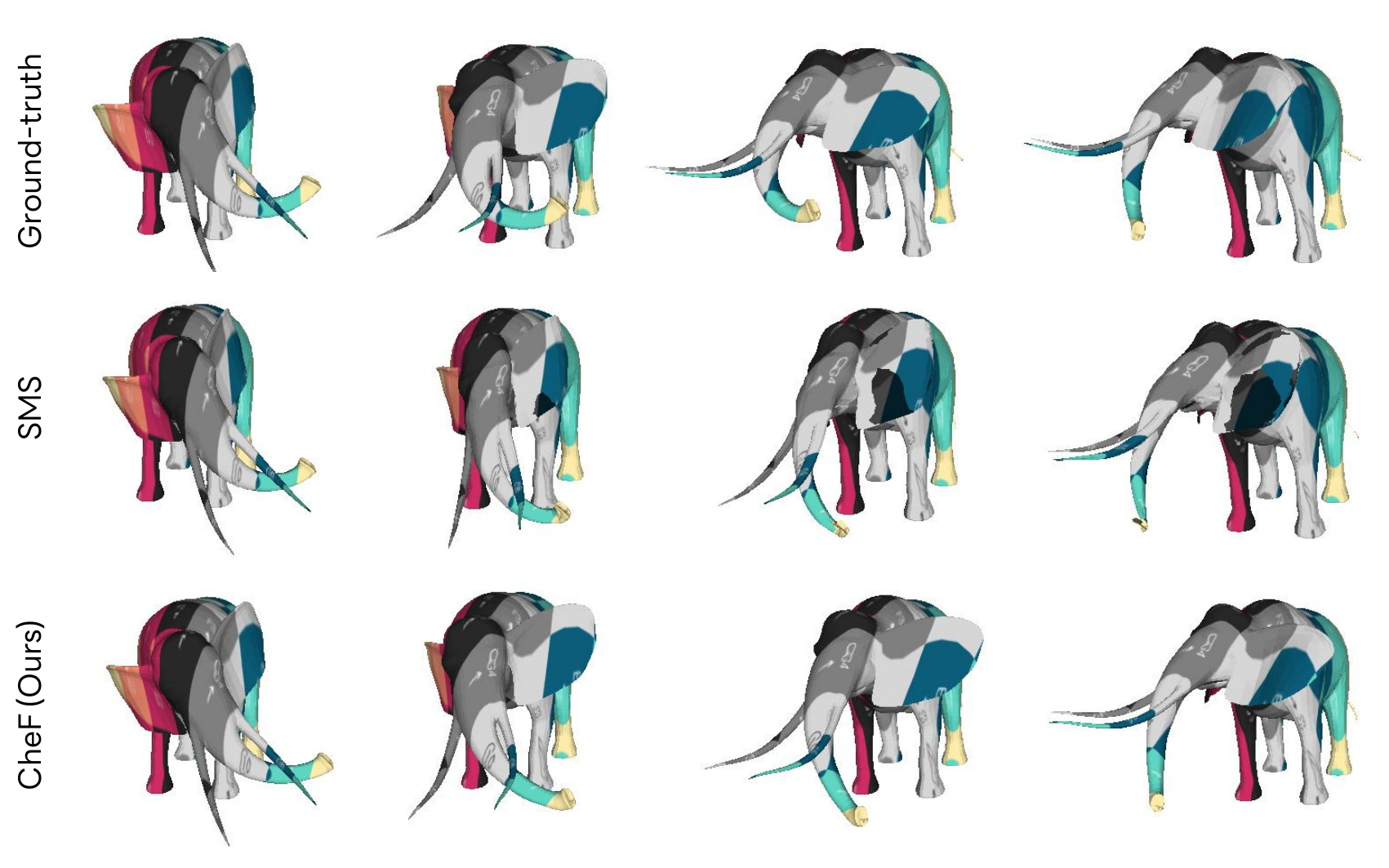}
    \caption{
    Joint matching and interpolation on DeformingThings4D under setting (a).
    }
    \label{fig:dt4d}
\end{wrapfigure}

In setting (a) of Tab.~\ref{tab:interpolation}, \oursAbbrv~achieves lower errors across all four metrics than NeuroMorph and Spectral Meets Spatial.
The comparison with Spectral Meets Spatial uses matched test-time refinement.

The lower Local J and J-velocity errors indicate closer agreement with the ground-truth local deformations and their consecutive-frame changes.
The surface distances also decrease.
Fig.~\ref{fig:dt4d} shows the reconstructed intermediate shapes.

\begin{table}[t]
\centering
\caption{
Shape interpolation accuracy under the three evaluation protocols.
\oursTab~denotes the metric trend variant.
}
\vspace{2mm}
\label{tab:interpolation}

\begingroup
\fontsize{8}{9.5}\selectfont
\setlength{\tabcolsep}{4pt}
\renewcommand{\arraystretch}{1.05}
\setlength{\dashlinedash}{1.5pt}
\setlength{\dashlinegap}{1.5pt}
\begin{tabular}{lcccc}
\toprule
Method
& \makecell{Local J $(\times 10)$ $\downarrow$}
& \makecell{J-velocity $(\times 10^2)$ $\downarrow$}
& \makecell{nCD $(\times 10^2)$ $\downarrow$}
& \makecell{nHD $(\times 10^2)$ $\downarrow$} \\
\midrule

\multicolumn{5}{c}{
    \textit{(a) Joint correspondence and interpolation}
} \\

NeuroMorph~\cite{eisenberger2021neuromorph}
& 2.77 & 7.08 & 2.78 & 12.56 \\

Spectral Meets Spatial~\cite{cao2024spectral}
& 1.71 & 5.41 & 2.04 & 7.86 \\

\oursTab
& \textbf{1.63}
& \textbf{5.05}
& \textbf{1.99}
& \textbf{7.41} \\

\addlinespace[1pt]
\cmidrule(lr){1-5}
\multicolumn{5}{c}{
    \textit{(b) Interpolation with ground-truth correspondences}
} \\

Linear vertices / Jacobians + Poisson
& 1.32 & 4.83 & 1.99 & 7.99 \\

NeuroMorph / Spectral Meets Spatial
& 1.35 & 5.13 & 2.09 & 7.88 \\

\oursTab
& \textbf{1.27}
& \textbf{4.54}
& \textbf{1.97}
& \textbf{7.19} \\

\addlinespace[1pt]
\cmidrule(lr){1-5}
\multicolumn{5}{c}{
    \textit{(c) Per-pair interpolation with ground-truth correspondences}
} \\

\hdashline
\multicolumn{5}{c}{\textit{Short-term pairs}} \\

4Deform~\cite{sang20254deform}
& 4.52 & 24.86 & 1.28 & 7.18 \\

NeuroMorph / Spectral Meets Spatial
& 1.11 & 4.35 & 1.01 & 3.73 \\

\oursTab
& \textbf{0.94}
& \textbf{3.93}
& \textbf{0.97}
& \textbf{3.62} \\

\hdashline
\multicolumn{5}{c}{\textit{Long-term pairs}} \\

NeuroMorph / Spectral Meets Spatial
& 2.77 & 6.16 & 2.01 & 8.43 \\

\oursTab
& \textbf{2.58}
& \textbf{5.68}
& \textbf{1.96}
& \textbf{8.27} \\

\bottomrule
\end{tabular}

\endgroup
\end{table}

Setting (b) examines interpolation after removing endpoint correspondence prediction errors.
Spectral Meets Spatial adopts the vertex displacement formulation of NeuroMorph~\cite{eisenberger2021neuromorph,cao2024spectral}.
We use its interpolator as a common vertex displacement baseline, denoted by NeuroMorph / Spectral Meets Spatial in settings (b) and (c).
For fixed reconstructed endpoints, linearly interpolating their Jacobians followed by Poisson reconstruction yields the same trajectory as linear vertex interpolation under the same translation convention.
The linear baseline thus provides a reference for evaluating the learned intermediate trajectory.
\oursAbbrv~achieves lower errors than both baselines across all four metrics.

Setting (c) further examines per-pair fitting without pretrained interpolation weights.
On short-term pairs, \oursAbbrv~achieves lower errors than 4Deform and the vertex displacement baseline across all four metrics.
The improvement over the vertex displacement baseline also holds for long-term pairs.

\begin{table*}[t]
\centering
\fontsize{8}{9.5}\selectfont
\setlength{\tabcolsep}{4pt}
\renewcommand{\arraystretch}{1.05}

\begin{minipage}[t]{0.485\textwidth}
    \vspace{0pt}
    \centering
    \caption{Ablation on representation design.}
    \label{tab:ablation-representation}
    \begin{adjustbox}{max width=\linewidth}
    \begin{tabular}{lcc}
        \toprule
        Variant
        & \makecell{End. error\\$(\times 10^2)\downarrow$}
        & \makecell{SA$_\sigma$\\$(\times 10)\downarrow$} \\
        \midrule
        \oursTab            & \textbf{4.5} & \textbf{0.39} \\
        Vertex coefficients & Deg.         & Deg. \\
        Sampled Jacobians   & 10.7         & 1.07 \\
        Endpoint Jacobian   & 4.8          & 0.60 \\
        \bottomrule
    \end{tabular}
    \end{adjustbox}
\end{minipage}
\hfill
\begin{minipage}[t]{0.485\textwidth}
    \vspace{0pt}
    \centering
    \caption{Ablation on trend regularization.}
    \label{tab:ablation-trend}
    \begin{adjustbox}{max width=\linewidth}
    \begin{tabular}{lcc}
        \toprule
        Variant
        & \makecell{End. error\\$(\times 10^2)\downarrow$}
        & \makecell{SA$_\sigma$\\$(\times 10)\downarrow$} \\
        \midrule
        Metric trend & \textbf{4.5} & \textbf{0.39} \\
        No trend     & Deg.         & Deg. \\
        Vertex trend & \textbf{4.5} & 1.28 \\
        ARAP trend   & \textbf{4.5} & 0.56 \\
        \bottomrule
    \end{tabular}
    \end{adjustbox}
\end{minipage}
\end{table*}

\subsection{Ablation studies}
\label{subsec:ablation}

We examine the trajectory representation and metric trend regularization on DT4D-H inter, a large benchmark with diverse shape pairs.
The ablations are evaluated on held-out pairs without test-time refinement.
Endpoint error is computed from the interpolator's reconstructed endpoint rather than the initial spectral correspondence prediction.
We report this error alongside SA$_\sigma$, since low surface-area variation alone does not establish interpolation quality.
Deg. denotes degenerate trajectories that remain near the source without producing meaningful intermediate deformation.

\paragraph{Representation design.}
Tab.~\ref{tab:ablation-representation} examines the deformation domain and temporal structure of the trajectory representation.
Predicting vertex displacement coefficients instead of per-face Jacobians produces degenerate trajectories.
Predicting Jacobians independently at sampled times avoids this collapse but yields higher endpoint error and SA$_\sigma$ than the shared coefficient representation.
The endpoint Jacobian variant linearly interpolates the local deformation from the source to the predicted endpoint.
Although it improves upon the sampled variant, both metrics remain higher than those of the full model.
Additional ablations on the temporal basis and polynomial order are provided in Appendix~\ref{app:trajectory_analysis}.
Appendix~\ref{app:ablation_representation_arap} reports the corresponding representation ablation with temporal ARAP on SMAL.

\paragraph{Trend regularization.}
Tab.~\ref{tab:ablation-trend} compares different forms of temporal guidance.
The vertex trend applies the trend loss directly to vertex trajectories.
The ARAP trend corresponds to setting the metric reference to the identity matrix at all times.
For the metric and vertex trends, we stop gradients through the predicted endpoint used to construct the reference path.
Without trend regularization, the trajectory remains near the source.
The remaining three variants achieve the same reported endpoint error but differ in surface-area variation.
The metric trend yields the lowest SA$_\sigma$ among these variants.

\begin{figure}[H]
\centering

\begin{minipage}[t]{0.485\textwidth}
    \vspace{0pt}
    \centering
    \captionof{table}{Effect of even-order Chebyshev terms.}
    \label{tab:ablation-modes}
    \fontsize{8}{9.5}\selectfont
    \setlength{\tabcolsep}{4pt}
    \renewcommand{\arraystretch}{1.05}
    \begin{adjustbox}{max width=\linewidth}
    \begin{tabular}{lcc}
        \toprule
        Variant
        & \makecell{End. error\\$(\times 10^2)\downarrow$}
        & \makecell{SA$_\sigma$\\$(\times 10)\downarrow$} \\
        \midrule
        Full          & \textbf{4.5} & \textbf{0.39} \\
        Odd inference & \textbf{4.5} & 1.12 \\
        Odd training  & \textbf{4.5} & 0.71 \\
        \bottomrule
    \end{tabular}
    \end{adjustbox}
\end{minipage}
\hfill
\begin{minipage}[t]{0.485\textwidth}
    \vspace{0pt}
    \centering
    \includegraphics[width=\linewidth]{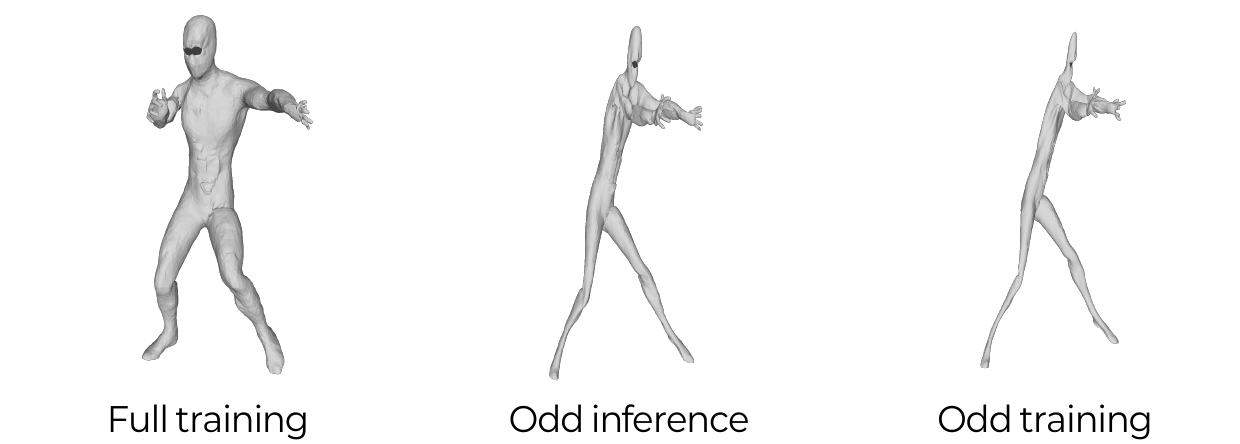}
    \captionof{figure}{Effect of even-order terms on intermediate shapes.}
    \label{fig:ablation-oddeven}
\end{minipage}

\end{figure}

\paragraph{Even-order terms.}
Tab.~\ref{tab:ablation-modes} examines the contribution of even-order terms to intermediate deformation.
Removing these terms at inference preserves the endpoint deformation but increases SA$_\sigma$ from 0.39 to 1.12.
Retraining with odd-order terms alone reduces SA$_\sigma$ to 0.71, which remains higher than that of the full model.
Fig.~\ref{fig:ablation-oddeven} illustrates the resulting differences in intermediate shapes.

\subsection{Analysis of endpoint protection}
\label{subsec:endpoint_protection_analysis}

We examine endpoint protection on SMAL, where matching shapes across animal categories often requires local stretch and shear.
Although temporal ARAP provides a useful rigidity prior, it may penalize the deformation required to fit a non-isometric target.

\begin{wraptable}{r}{0.45\columnwidth}
    \centering
    \caption{Ablation on temporal ARAP and endpoint protection.}
    \label{tab:ablation-temporal}
    \fontsize{8}{9.5}\selectfont
    \setlength{\tabcolsep}{4pt}
    \renewcommand{\arraystretch}{1.05}
    \begin{adjustbox}{max width=\linewidth}
    \begin{tabular}{lcc}
        \toprule
        Variant
        & \makecell{Geo.\\$(\times 10^2)\downarrow$}
        & AUC $\uparrow$ \\
        \midrule
        w/o temporal ARAP & 4.4 & 61.7 \\
        Unprojected       & 3.2 & 72.0 \\
        Even-only         & \multicolumn{2}{c}{Diverged} \\
        \oursTab~+ ARAP   & \textbf{2.6} & \textbf{75.0} \\
        \bottomrule
    \end{tabular}
    \end{adjustbox}
\end{wraptable}

\paragraph{Temporal ARAP.}
Tab.~\ref{tab:ablation-temporal} examines the effect of temporal ARAP and its gradient projection on matching accuracy.
Adding temporal ARAP reduces the geodesic error from 4.4 to 3.2.
Projecting its gradient onto the full endpoint-null subspace further reduces the error to 2.6.
Restricting the gradient to even-order coefficients also removes endpoint-active directions but excludes endpoint-preserving combinations of odd-order coefficients.
This variant diverges after temporal ARAP is activated.

\begin{wraptable}{r}{0.45\columnwidth}
    \centering
    \caption{
    Endpoint drift under an isolated temporal ARAP update.
    Drift measures the change in the predicted endpoint.
    }
    \label{tab:endpoint_interference}
    \fontsize{8}{9.5}\selectfont
    \setlength{\tabcolsep}{4pt}
    \renewcommand{\arraystretch}{1.05}
    \begin{adjustbox}{max width=\linewidth}
    \begin{tabular}{lcc}
        \toprule
        Update
        & \makecell{ARAP\\reduction $\uparrow$}
        & \makecell{Endpoint drift\\$(\times 10^3)\downarrow$} \\
        \midrule
        Unprojected  & 29.23\% & 18.275 \\
        Norm-matched & 17.77\% & 8.716 \\
        Projected    & 12.99\% & \textbf{4.914} \\
        \bottomrule
    \end{tabular}
    \end{adjustbox}
\end{wraptable}

\paragraph{Endpoint interference.}
The projected gradient preserves the endpoint deformation under direct coefficient updates, but this property does not necessarily hold for updates to the shared generator.
We therefore apply an isolated temporal ARAP update to each of the 248 directed SMAL test pairs.
As shown in Tab.~\ref{tab:endpoint_interference}, the projected update reduces temporal ARAP for every pair while reducing endpoint drift by 73.1\% relative to the unprojected update.
To account for the change in gradient magnitude, we also rescale the unprojected gradient to match the norm of the projected gradient.
Projection reduces endpoint drift by 43.6\% relative to this norm-matched update, although the reduction in ARAP energy is smaller.

\paragraph{Endpoint non-isometry.}
We further examine whether endpoint interference depends on the deformation required to reach the target.
Using GT correspondences, we measure endpoint non-isometry as the area-weighted logarithmic strain of the source-to-target deformation.
The degradation in endpoint alignment after an unprojected update is positively correlated with this strain (Spearman $\rho=0.501$).
The correlation decreases to $\rho=0.327$ with norm matching and further to $\rho=0.157$ with projection.
The reduction in alignment degradation due to projection is itself positively correlated with strain ($\rho=0.505$).
These results suggest that endpoint protection is particularly useful when fitting the target requires larger non-isometric deformation.

\section{Conclusion}
\label{sec:conclusion}

We introduced \emph{Chebyshev Differential Flows} (CheF), an unsupervised framework for joint dense shape matching and continuous interpolation from endpoint pairs.
Shifted Chebyshev polynomials parameterize per-face Jacobian trajectories with guidance from a spectral functional-map branch.
The endpoint deformation depends only on the sum of odd-order coefficients, allowing the interior trajectory to vary without changing the endpoint.
We regularize these trajectories using an endpoint-conditioned metric trend or temporal ARAP with endpoint-null gradient projection.
CheF achieves competitive matching accuracy across near-isometric and non-isometric benchmarks and improves interpolation accuracy over the vertex displacement baseline.
Our analysis shows that endpoint-null projection reduces interference between temporal rigidity and endpoint fitting.

\paragraph{Limitations.}
Unlike methods designed solely for shape matching, CheF remains sensitive to the initial rigid alignment of the input shapes.
It also preserves the source connectivity and cannot model topology changes such as cuts or merges.
Partial inputs require overlap estimation, while noisy or non-manifold meshes may need preprocessing.

\paragraph{Acknowledgments}
This work was supported by the National Research Foundation of Korea (NRF) grant funded by the Korea government (MSIT) (No. RS-2026-25486241, 50\%; No. RS-2022-NR070832, 25\%), the Institute of Information \& communications Technology Planning \& Evaluation (IITP) under the artificial intelligence semiconductor support program to nurture the best talents (IITP-(2025)-RS-2023-00253914, 25\%) grant funded by the Korea government (MSIT) and Hanyang University (No. HY202500000003991).

{\small
\bibliographystyle{plainnat} 
\bibliography{neurips_2026}
}

\newpage

\appendix
\section{Theoretical analysis}
\label{app:chebyshev_theory}

We provide proofs and further analysis of the trajectory formulation and regularization introduced in Sec.~\ref{sec:method}.

\subsection{Chebyshev endpoint structure and gradient projection}
\label{app:proof_oddeven}

\paragraph{Proof of Proposition~\ref{prop:method_oddeven}.}
\begin{proof}
Since $T_m(-1)=(-1)^m$ and $T_m(1)=1$, the shifted basis in Eq.~\ref{eq:ambient_cheb} satisfies $\beta_m(0)=0$ and $\beta_m(1)=1-(-1)^m$.
Thus $\beta_m(1)$ equals zero for even $m$ and two for odd $m$, giving $\tilde P_f(1)=I_3+2\sum_{m\in\mathcal O}\tilde C_{f,m}$.
For any coefficient perturbation $\delta\tilde C_{f,m}$, the resulting endpoint variation is
\[
    \delta\tilde P_f(1)
    =
    2\sum_{m\in\mathcal O}\delta\tilde C_{f,m}.
\]
The endpoint is therefore preserved if and only if the odd-order perturbations sum to zero.
\end{proof}

\paragraph{Proof of Proposition~\ref{prop:endpoint_null_projection}.}
\begin{proof}
By Proposition~\ref{prop:method_oddeven}, the endpoint-null subspace for face $f$ consists of coefficient directions $h_f=\{h_{f,m}\}_{m=1}^{M}$ satisfying $\sum_{m\in\mathcal O}h_{f,m}=0$.
Subtracting the mean odd-mode gradient gives
\[
    \sum_{m\in\mathcal O}g_{f,m}^{\mathrm{null}}
    =
    \sum_{m\in\mathcal O}g_{f,m}
    -
    |\mathcal O|\bar g_f^{\mathrm{odd}}
    =0.
\] 
Hence the projected gradient belongs to the endpoint-null subspace.
For any direction $h_f$ in this subspace, the removed component satisfies
\begin{align*}
    \sum_{m=1}^{M}
    \left\langle
        g_{f,m}-g_{f,m}^{\mathrm{null}},h_{f,m}
    \right\rangle_F
    &=
    \left\langle
        \bar g_f^{\mathrm{odd}},
        \sum_{m\in\mathcal O}h_{f,m}
    \right\rangle_F
    =0.
\end{align*}
The removed component is orthogonal to every endpoint-null direction, which establishes the orthogonal projection.
\end{proof}

\subsection{Exact integration of metric trend}
\label{app:proof_metric_trend_exact}

\begin{proposition}[Exact integration of trend energy]
\label{prop:method_metric_trend_exact}
For a Chebyshev expansion of order $M$, Gauss--Legendre quadrature with $Q\geq 2M+1$ nodes evaluates the trend energy in Eq.~\ref{eq:metric_trend_loss_method} exactly.
\end{proposition}

\begin{proof}
By Eq.~\ref{eq:ambient_cheb}, each entry of $\tilde P_f(t)$ is a polynomial of degree at most $M$.
Each entry of $\tilde G_f(t)=\tilde P_f(t)^\top\tilde P_f(t)$ therefore has degree at most $2M$.
Since the reference path $L_f(t)$ in Eq.~\ref{eq:metric_path_residual_method} is linear in $t$, the residual $R_f(t)$ also has entries of degree at most $2M$.
The squared Frobenius norm $\|R_f(t)\|_F^2$ is thus a polynomial of degree at most $4M$.
Gauss--Legendre quadrature with $Q$ nodes integrates polynomials of degree up to $2Q-1$ exactly.
The integral is therefore exact whenever $2Q-1\geq 4M$, or equivalently $Q\geq 2M+1$.
\end{proof}

\subsection{Spatial smoothness of deformation trajectories}
\label{app:proof_endpoint_trend_smoothness}

The endpoint smoothness loss regularizes the deformation matrices at $t=1$, while the metric trend regularizes deviations from the endpoint-conditioned reference path.
The following result relates these two terms to spatial variation along the trajectory.

\begin{proposition}[Endpoint smoothness propagates through trend residuals]
\label{prop:method_endpoint_trend_smoothness}
For adjacent faces $f$ and $g$, let $\mathcal E_f=\int_0^1\|R_f(t)\|_F^2\,dt$, with $R_f(t)$ defined in Eq.~\ref{eq:metric_path_residual_method}.
Then
\begin{equation}
    \int_0^1\|\tilde G_f(t)-\tilde G_g(t)\|_F^2\,dt
    \leq
    \frac{2}{3}\|\tilde G_f(1)-\tilde G_g(1)\|_F^2
    +4\mathcal E_f+4\mathcal E_g.
    \label{eq:trend_smoothness_integral_method}
\end{equation}
\end{proposition}

\begin{proof}
Let $\Delta G_{fg}=\tilde G_f(1)-\tilde G_g(1)$.
Subtracting the metric decompositions in Eq.~\ref{eq:metric_path_residual_method} gives $\tilde G_f(t)-\tilde G_g(t)=t\Delta G_{fg}+R_f(t)-R_g(t)$.
Applying $\|a+b\|_F^2\leq 2\|a\|_F^2+2\|b\|_F^2$ twice yields
\[
    \|\tilde G_f(t)-\tilde G_g(t)\|_F^2
    \leq
    2t^2\|\Delta G_{fg}\|_F^2
    +4\|R_f(t)\|_F^2
    +4\|R_g(t)\|_F^2.
\]
Integrating over $t\in[0,1]$ and using $\int_0^1t^2\,dt=1/3$ gives the stated bound.
\end{proof}

\paragraph{Endpoint matrix and metric smoothness.}
Our smoothness loss acts on the endpoint deformation matrices rather than their induced metrics.
Writing $P_f=\tilde P_f(1)$ and $P_g=\tilde P_g(1)$, we have
\[
    \|\tilde G_f(1)-\tilde G_g(1)\|_F
    \leq
    (\|P_f\|_2+\|P_g\|_2)\|P_f-P_g\|_F.
\]
This follows by expanding $P_f^\top P_f-P_g^\top P_g=P_f^\top(P_f-P_g)+(P_f-P_g)^\top P_g$ and applying the triangle inequality and norm submultiplicativity.
Thus endpoint matrix smoothness controls endpoint metric variation when the deformation matrices remain bounded.

\paragraph{Relation to restricted Jacobians.}
Since $J_f(t)=\tilde P_f(t)B_f$, the induced tangent metric satisfies $J_f(t)^\top J_f(t)=B_f^\top\tilde G_f(t)B_f$.
Restriction to a common orthonormal tangent basis cannot increase the Frobenius norm of the metric difference.
For adjacent faces with different tangent bases, the restricted Jacobian difference satisfies
\[
    \|J_f(t)-J_g(t)\|_F
    \leq
    \|\tilde P_f(t)-\tilde P_g(t)\|_F
    +\|\tilde P_g(t)(B_f-B_g)\|_F,
\]
where $B_f$ has orthonormal columns.
The second term accounts for the difference between the source tangent frames.

\subsection{Temporal ARAP under a fixed endpoint}
\label{app:fixed_endpoint_arap}

We consider an isotropic quadratic model of incremental strain to interpret trajectory regularization under a fixed endpoint.
The analysis is local and concerns ambient deformation rather than the edge-based ARAP energy used during training.

\paragraph{Local distance to rigidity.}
Consider the relative deformation between consecutive states, $F_{f,k}=\tilde P_f(t_{k+1})\tilde P_f(t_k)^{-1}$, assuming that $\tilde P_f(t_k)$ is nonsingular.
For an orientation-preserving deformation, the polar decomposition gives $F_{f,k}=R_{f,k}U_{f,k}$, where $R_{f,k}\in\mathrm{SO}(3)$ and $U_{f,k}\succ0$.
The local deviation from rigidity satisfies
\begin{equation}
    \min_{Q\in\mathrm{SO}(3)}\|F_{f,k}-Q\|_F^2
    =
    \|U_{f,k}-I_3\|_F^2.
    \label{eq:app_polar_arap}
\end{equation}
Let $S_{f,k}=\log U_{f,k}$ denote the incremental logarithmic strain.
For small strain, $\|U_{f,k}-I_3\|_F^2=\|S_{f,k}\|_F^2+O(\|S_{f,k}\|_F^3)$.
This yields an isotropic quadratic model of incremental logarithmic strain.
Unlike this ambient model, the edge-based ARAP energy depends on the reconstructed surface and its local edge geometry.

\paragraph{Distribution of prescribed endpoint strain.}
Suppose the fixed endpoint requires a total logarithmic strain $S_f^\star$.
Expressing the incremental strains in a common local frame gives $\sum_{k=0}^{K-1}S_{f,k}\approx S_f^\star$ to first order in the small-strain regime.
For uniformly spaced time steps, the resulting quadratic model is
\begin{equation}
    \min_{\{S_{f,k}\}}
    \sum_{k=0}^{K-1}\|S_{f,k}\|_F^2
    \quad
    \mathrm{s.t.}
    \quad
    \sum_{k=0}^{K-1}S_{f,k}=S_f^\star.
    \label{eq:app_uniform_strain_problem}
\end{equation}
By the Cauchy--Schwarz inequality, the objective is bounded below by $\|S_f^\star\|_F^2/K$, with equality when $S_{f,k}=S_f^\star/K$ for all $k$.
The accumulated strain therefore follows $S_f(t)\approx tS_f^\star$, corresponding to a stretch trajectory $U_f(t)\approx\exp(tS_f^\star)$.
The quadratic model therefore favors equal increments of the prescribed endpoint strain.

\paragraph{Connection to endpoint-null coordinates.}
Let $\Delta_f=\tilde P_f(1)-I_3$ denote the endpoint deformation increment.
The Chebyshev trajectory in Eq.~\ref{eq:ambient_cheb} can be decomposed as
\begin{equation}
    \tilde P_f(t)=I_3+t\Delta_f+H_f(t),
    \qquad
    H_f(t)=\sum_{m=1}^{M}\tilde C_{f,m}\bigl(\beta_m(t)-t\beta_m(1)\bigr).
    \label{eq:app_endpoint_decomposition}
\end{equation}
Since $H_f(0)=H_f(1)=0$, coefficient changes in the endpoint-null subspace modify only the residual trajectory $H_f(t)$.
The projection in Proposition~\ref{prop:endpoint_null_projection} allows temporal ARAP to act along these directions.
The equal-strain solution derived above applies to the isotropic quadratic model and need not minimize the edge-based ARAP energy.

\section{Implementation details}
\label{app:interpolation_objectives}

\subsection{Spectral regularization}
\label{app:functional_map}

Following Spectral Meets Spatial~\cite{cao2024spectral}, we compute bidirectional functional maps from the descriptors extracted by the Siamese feature network.
Each functional map is obtained by solving a regularized least-squares problem that combines descriptor preservation and Laplacian commutativity.
These terms are used within the functional map solver rather than directly as training losses.

Let $\mathcal D=\{(\mathcal X,\mathcal Y),(\mathcal Y,\mathcal X)\}$ denote the two mapping directions.
The spectral objective combines bijectivity, orthogonality and coupling losses,
\begin{equation}
    \begin{aligned}
    \mathcal L_{\mathrm{bij}}
    &=
    \sum_{(\mathcal U,\mathcal V)\in\mathcal D}
    \|C_{\mathcal U\mathcal V}C_{\mathcal V\mathcal U}-I\|_F^2, \\
    \mathcal L_{\mathrm{orth}}
    &=
    \sum_{(\mathcal U,\mathcal V)\in\mathcal D}
    \|C_{\mathcal U\mathcal V}^{\top}C_{\mathcal U\mathcal V}-I\|_F^2, \\
    \mathcal L_{\mathrm{couple}}
    &=
    \sum_{(\mathcal U,\mathcal V)\in\mathcal D}
    \|C_{\mathcal U\mathcal V}
    -\Phi_{\mathcal V}^{\dagger}
    \Pi_{\mathcal V\mathcal U}
    \Phi_{\mathcal U}\|_F^2,
    \end{aligned}
    \label{eq:app_spectral_losses}
\end{equation}
where $\Phi_{\mathcal U}$ and $\Phi_{\mathcal V}$ denote the Laplace--Beltrami eigenbases of the respective shapes.
The coupling loss enforces agreement between the functional maps and their corresponding soft pointwise maps.
The total spectral objective is $\mathcal L_{\mathrm{spectral}}=\mathcal L_{\mathrm{bij}}+\mathcal L_{\mathrm{orth}}+\mathcal L_{\mathrm{couple}}$.

\subsection{Endpoint-conditioned metric trend}
\label{app:metric_trend_objective}

\paragraph{Endpoint fitting.}
Let $V_{\mathcal U\rightarrow\mathcal V}(t)$ denote the trajectory from shape $\mathcal U$ to shape $\mathcal V$.
Both interpolation formulations use the bidirectional endpoint alignment loss following~\cite{cao2024spectral},
\begin{equation}
    \mathcal L_{\mathrm{align}}
    =
    \sum_{(\mathcal U,\mathcal V)\in\mathcal D}
    \|V_{\mathcal U\rightarrow\mathcal V}(1)
    -\Pi_{\mathcal U\mathcal V}V_{\mathcal V}\|_F^2.
    \label{eq:app_align_loss}
\end{equation}
For the metric trend formulation, we additionally fit the predicted endpoint deformation to the local deformation cue $\Theta_f$,
\begin{equation}
    \mathcal L_{\mathrm{jac}}
    =
    \frac{1}{\sum_f A_f}
    \sum_f A_f
    \|\tilde P_f(1)-\Theta_f\|_F^2,
    \label{eq:app_jac_loss}
\end{equation}
where $A_f$ denotes the source face area.

\paragraph{Endpoint regularization.}
Without temporal ARAP, endpoint fitting and metric trend regularization alone can produce degenerate meshes.
We therefore regularize the endpoint deformation using smoothness and determinant losses.
Let $H$ denote the row-normalized neighboring-face averaging operator.
We regularize the endpoint deformation using
\begin{equation}
    \begin{aligned}
    \mathcal L_{\mathrm{smooth}}
    &=
    \frac{1}{\sum_f A_f}
    \sum_f A_f
    \|\tilde P_f(1)-(H\tilde P(1))_f\|_F^2, \\
    \mathcal L_{\mathrm{det}}
    &=
    \frac{1}{\sum_f A_f}
    \sum_f A_f
    \bigl(\det(\tilde P_f(1))-1\bigr)^2.
    \end{aligned}
    \label{eq:app_endpoint_regularization}
\end{equation}
The smoothness loss discourages abrupt changes in deformation between adjacent faces, while the determinant loss penalizes deviations from unit determinant.

\paragraph{Full objective.}
The interpolation objective combines the endpoint losses with the metric trend in Eq.~\ref{eq:metric_trend_loss_method},
\begin{equation}
    \mathcal L_{\mathrm{interp}}
    =
    \lambda_{\mathrm{align}}\mathcal L_{\mathrm{align}}
    +\lambda_{\mathrm{jac}}\mathcal L_{\mathrm{jac}}
    +\lambda_{\mathrm{smooth}}\mathcal L_{\mathrm{smooth}}
    +\lambda_{\mathrm{det}}\mathcal L_{\mathrm{det}}
    +\lambda_{\mathrm{trend}}\mathcal L_{\mathrm{trend}}.
    \label{eq:app_metric_trend_objective}
\end{equation}

\subsection{Projected temporal ARAP}
\label{app:projected_arap_objective}

In place of the metric trend and its associated endpoint regularizers, we use temporal ARAP and trajectory symmetry following~\cite{cao2024spectral}.
The endpoint alignment loss remains as defined in Eq.~\ref{eq:app_align_loss}.

\paragraph{Temporal ARAP.}
For two vertex embeddings $A$ and $B$ with the same connectivity, the ARAP energy is
\begin{equation}
    E_{\mathrm{arap}}(A,B)
    =
    \min_{\{R_i\in\mathrm{SO}(3)\}}
    \sum_i\sum_{j\in\mathcal N_i}
    \|R_i(A_i-A_j)-(B_i-B_j)\|_2^2,
    \label{eq:app_arap_energy}
\end{equation}
where $\mathcal N_i$ denotes the one-ring neighbors of vertex $i$.
The temporal ARAP loss sums this energy over consecutive states in both directions,
\begin{equation}
    \mathcal L_{\mathrm{arap}}
    =
    \sum_{(\mathcal U,\mathcal V)\in\mathcal D}
    \sum_{k=0}^{K-1}
    E_{\mathrm{arap}}
    \bigl(V_{\mathcal U\rightarrow\mathcal V}(t_k),
    V_{\mathcal U\rightarrow\mathcal V}(t_{k+1})\bigr),
    \label{eq:app_arap_loss}
\end{equation}
where $t_k=k/K$.
During backpropagation, we apply the projection in Proposition~\ref{prop:endpoint_null_projection} only to the coefficient gradient induced by this loss.

\paragraph{Trajectory symmetry.}
Without trajectory symmetry, we observe that temporal ARAP tends to drive the predicted deformation toward the identity.
We therefore encourage the forward and reverse trajectories to agree at complementary times under the soft correspondence, following~\cite{cao2024spectral},
\begin{equation}
    \mathcal L_{\mathrm{sym}}
    =
    \sum_{(\mathcal U,\mathcal V)\in\mathcal D}
    \sum_{k=1}^{K-1}
    \|V_{\mathcal U\rightarrow\mathcal V}(t_k)
    -\Pi_{\mathcal U\mathcal V}
    V_{\mathcal V\rightarrow\mathcal U}(1-t_k)\|_F^2.
    \label{eq:app_sym_loss}
\end{equation}

\paragraph{Full objective.}
The interpolation objective is
\begin{equation}
    \mathcal L_{\mathrm{interp}}
    =
    \lambda_{\mathrm{align}}\mathcal L_{\mathrm{align}}
    +\lambda_{\mathrm{arap}}\mathcal L_{\mathrm{arap}}
    +\lambda_{\mathrm{sym}}\mathcal L_{\mathrm{sym}}.
    \label{eq:app_interp_objective}
\end{equation}
To balance the spectral and interpolation objectives, we use one quarter of the original interpolation loss weights in Spectral Meets Spatial~\cite{cao2024spectral}.
This gives $\lambda_{\mathrm{align}}=1.25$, $\lambda_{\mathrm{arap}}=25$ and $\lambda_{\mathrm{sym}}=0.25$.

\paragraph{Gradient scaling.}
To balance the gradients from the spectral and interpolation branches, we scale the gradient flowing back through the deformation cue $\Theta_f$ at the input of the coefficient generator by $0.01$.
This operation leaves the forward value of $\Theta_f$ unchanged and does not affect other gradient paths.

\subsection{Training and inference}
\label{app:inference_recovery}
\label{app:experimental_setting}

\paragraph{Network architecture.}
We use DiffusionNet~\cite{sharp2022diffusionnet} as the shared feature extractor and ResnetECPos as the coefficient generator.
The default Chebyshev order is $M=4$.

\paragraph{Training configuration.}
We use AdamW with a learning rate of $10^{-4}$, weight decay of $10^{-2}$ and batch size of one.
Models are trained for 20 epochs with a fixed random seed of 1234.
All experiments are conducted on an NVIDIA RTX A6000 GPU.

\paragraph{Poisson reconstruction.}
We resolve the translation ambiguity of Poisson reconstruction by centering the reconstructed vertex embedding $\widetilde V(t)$ using the source lumped mass matrix $M_{\mathcal X}$,
\begin{equation}
    V(t)=\widetilde V(t)-\mathbf 1c(\widetilde V(t)),
    \qquad
    c(Z)=
    \frac{\mathbf 1^\top M_{\mathcal X}Z}
         {\mathbf 1^\top M_{\mathcal X}\mathbf 1}.
    \label{eq:app_centroid_gauge}
\end{equation}
The input meshes are centered using the same convention.

\paragraph{Test-time refinement.}
When parameter refinement is enabled, we update the pretrained network for 15 iterations on each test pair using its training objective.
We then perform spatial alignment following Spectral Meets Spatial~\cite{cao2024spectral}, optimizing an additional deformation field with Chamfer alignment and Dirichlet regularization while keeping the network parameters fixed.
The final pointwise correspondence is obtained by nearest-neighbor search between the aligned endpoint and the target vertices.

\subsection{Datasets and evaluation protocols}
\label{app:datasets_protocols}

\paragraph{Shape matching.}
We follow the benchmark splits of~\cite{cao2023unsupervised}, using independently remeshed FAUST and SCAPE meshes.
SHREC'19 uses models trained on FAUST + SCAPE and SMAL uses disjoint training and test animal categories.

\paragraph{Learned interpolation: settings (a) and (b).}
We use the \texttt{elephantLN0} sequences from DeformingThings4D~\cite{li20214dcomplete}, training on \texttt{act2,3,4,5,8} and testing on \texttt{act1,6,7}.
Each training animation contributes 500 endpoint pairs with frame gaps of 7--11.
Evaluation uses adjacent pairs from keyframes 0, 10, 18, 28, 39, 47 and 54.
Setting (a) uses predicted endpoint maps, while setting (b) uses GT endpoint maps with the spectral branch removed.

\paragraph{Per-pair interpolation: setting (c).}
We use 19 fixed-connectivity animal sequences with six short-term pairs and 13 long-term pairs per sequence.
Short-term pairs span 7--11 frames, while long-term pairs span 15--54 frames.
For \oursAbbrv~and the vertex displacement baseline, a new interpolation network is optimized from random initialization for 1,000 steps per pair using identity GT endpoint maps.
We evaluate 4Deform using its Pairs S/S configuration on short-term pairs only.

\paragraph{Ablation protocols.}
The metric trend ablations use held-out DT4D-H inter pairs without test-time parameter refinement.
The deformation validity analysis follows the short-term per-pair protocol in setting (c).
We examine endpoint protection using cross-category SMAL pairs.

GT intermediate shapes are used only for evaluation in all interpolation settings.

\subsection{Evaluation metrics}
\label{app:evaluation_metrics}

\paragraph{Correspondence accuracy.}
We report mean normalized geodesic error following~\cite{cao2023unsupervised}.
For the SMAL ablations, we additionally report the normalized area under the PCK curve (AUC).
Endpoint error in the DT4D-H inter ablations is computed from the reconstructed endpoint rather than the initial spectral correspondence prediction.

\paragraph{Local deformation accuracy.}
For each face, we construct a local frame $E_f$ from two face edges and the unit normal as in Sec.~\ref{sec:method}.
Let $\widehat D_f(t)=\widehat E_f(t)E_{\mathcal X,f}^{-1}$ and $D_f^\star(t)=E_f^\star(t)E_{\mathcal X,f}^{-1}$ denote the predicted and GT deformation matrices relative to the source.
Local J measures their area-weighted Frobenius RMSE,
\begin{equation}
    e_{\mathrm J}(t)
    =
    \left(
    \frac{\sum_f A_f
    \|\widehat D_f(t)-D_f^\star(t)\|_F^2}
    {\sum_f A_f}
    \right)^{1/2}.
    \label{eq:app_local_j_metric}
\end{equation}
J-velocity measures the corresponding error in consecutive-frame differences,
\begin{equation}
    e_{\mathrm{Jvel}}(t_k)
    =
    \left(
    \frac{\sum_f A_f
    \|\Delta\widehat D_f(t_k)-\Delta D_f^\star(t_k)\|_F^2}
    {\sum_f A_f}
    \right)^{1/2},
    \label{eq:app_j_velocity_metric}
\end{equation}
where $\Delta D_f(t_k)=D_f(t_{k+1})-D_f(t_k)$.
We use frame differences without dividing by the time interval.
Local J is averaged over intermediate frames, while J-velocity is aggregated using the temporal RMS over consecutive intermediate frames.
Both metrics are then averaged equally across shape pairs.

\paragraph{Surface accuracy.}
We measure normalized Chamfer distance (nCD) and Hausdorff distance (nHD) using 4,096 area-weighted surface samples per mesh.
Predicted and GT meshes are restored to their original scale and centroid-aligned to remove the translation ambiguity.
Both distances are normalized by a class-specific scale computed from the training sequences.
We average the errors over intermediate frames within each pair and then equally across pairs.

\paragraph{Geometric validity.}
We report surface-area standard deviation (SA$_\sigma$) following~\cite{sang20254deform} and deformation distortion (Strain).
Det.\ denotes the mean minimum determinant, while Flip measures the percentage of pairs with at least one face flip.

\paragraph{Endpoint interference.}
We measure endpoint drift as the change in the predicted endpoint following an isolated temporal ARAP update.
Endpoint alignment degradation measures the corresponding change in the endpoint alignment error.
To quantify endpoint non-isometry, we use the area-weighted logarithmic strain of the source-to-target deformation computed from GT correspondences.
We report Spearman correlations between this strain and the alignment degradation induced by each update.

\section{Additional experiments}
\label{app:trajectory_analysis}

\subsection{Temporal parameterization}
\label{app:temporal_parameterization}

We examine the choice of temporal basis and polynomial order under both interpolation objectives.
We evaluate the metric trend formulation on DT4D-H inter and the projected temporal ARAP formulation on SMAL.

\begin{table}[t]
\centering

\begin{minipage}[t]{0.49\textwidth}
\vspace{0pt}
\centering
\caption{Effect of temporal basis at $M=4$.}
\vspace{1mm}
\label{tab:ablation-basis}

\begingroup
\fontsize{8}{9.5}\selectfont
\setlength{\tabcolsep}{3pt}
\renewcommand{\arraystretch}{1.05}

\begin{adjustbox}{max width=\linewidth}
\begin{tabular}{lcccc}
\toprule
& \multicolumn{2}{c}{Metric trend}
& \multicolumn{2}{c}{Temporal ARAP} \\
\cmidrule(lr){2-3}
\cmidrule(lr){4-5}
Basis
& \makecell{End. error\\$(\times 10^2)\downarrow$}
& \makecell{SA$_\sigma$\\$(\times 10)\downarrow$}
& \makecell{Geo.\\$\downarrow$}
& \makecell{AUC\\$\uparrow$} \\
\midrule
Chebyshev & \textbf{4.5} & 0.39 & \textbf{2.6} & 75.0 \\
Monomial  & 4.7 & 0.79 & 7.6 & 60.9 \\
Legendre  & 4.6 & 0.49 & \textbf{2.6} & \textbf{75.2} \\
Bernstein & 12.0 & \textbf{0.31} & -- & -- \\
\bottomrule
\end{tabular}
\end{adjustbox}
\endgroup
\end{minipage}
\hfill
\begin{minipage}[t]{0.49\textwidth}
\vspace{0pt}
\centering
\caption{Effect of Chebyshev order.}
\vspace{1mm}
\label{tab:ablation-order}

\begingroup
\fontsize{8}{9.5}\selectfont
\setlength{\tabcolsep}{3pt}
\renewcommand{\arraystretch}{1.05}

\begin{adjustbox}{max width=\linewidth}
\begin{tabular}{lcccc}
\toprule
& \multicolumn{2}{c}{Metric trend}
& \multicolumn{2}{c}{Temporal ARAP} \\
\cmidrule(lr){2-3}
\cmidrule(lr){4-5}
Order
& \makecell{End. error\\$(\times 10^2)\downarrow$}
& \makecell{SA$_\sigma$\\$(\times 10)\downarrow$}
& \makecell{Geo.\\$\downarrow$}
& \makecell{AUC\\$\uparrow$} \\
\midrule
$M=1$ & 4.6 & 0.97 & 3.0 & 72.9 \\
$M=2$ & \textbf{4.5} & 0.72 & 2.7 & 74.1 \\
$M=4$ & \textbf{4.5} & 0.39 & \textbf{2.6} & \textbf{75.0} \\
$M=6$ & 4.6 & \textbf{0.17} & 3.0 & 72.9 \\
\bottomrule
\end{tabular}
\end{adjustbox}
\endgroup
\end{minipage}
\end{table}

\begin{wrapfigure}{r}{0.45\linewidth}
    \centering
    \includegraphics[width=\linewidth]{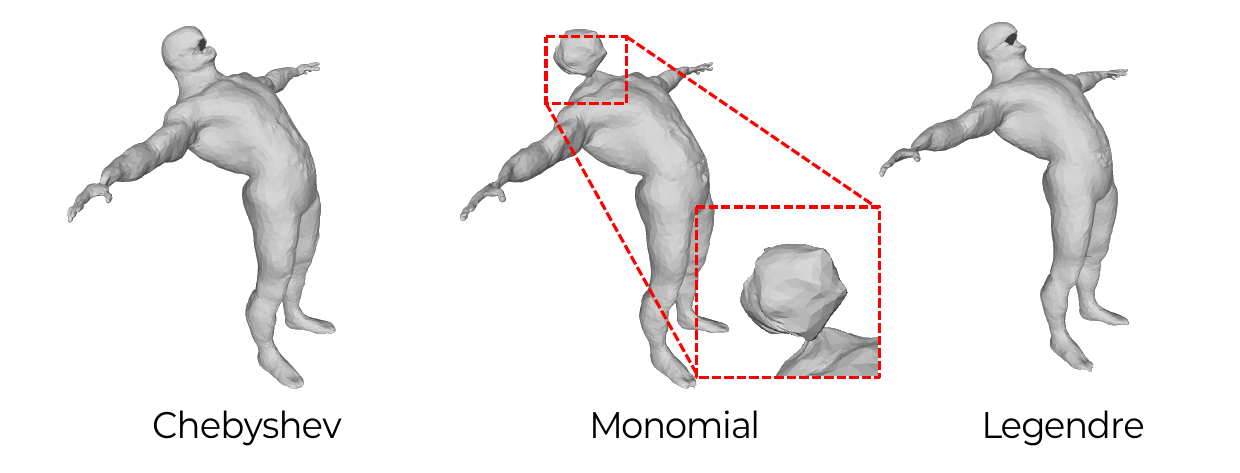}
    \caption{Qualitative comparison of temporal bases.}
    \label{fig:ablation-polynomial}
\end{wrapfigure}

\paragraph{Temporal basis.}
Tab.~\ref{tab:ablation-basis} compares different temporal bases at the same polynomial order.
Under the metric trend objective, Chebyshev achieves lower endpoint error and surface-area variation than Monomial and Legendre.
Under projected temporal ARAP, Chebyshev and Legendre achieve comparable matching accuracy, while Monomial performs worse.
At a fixed order, complete polynomial bases span the same polynomial space.
The observed differences thus reflect the choice of parameterization and its interaction with optimization rather than differences in representational capacity.
Fig.~\ref{fig:ablation-polynomial} provides a qualitative comparison under the metric trend objective.

\paragraph{Polynomial order.}
Tab.~\ref{tab:ablation-order} examines the effect of increasing the Chebyshev order $M$.
Under the metric trend objective, increasing the order reduces surface-area variation, with a slight increase in endpoint error at $M=6$.
Under projected temporal ARAP, matching accuracy improves up to $M=4$ and decreases at $M=6$.
We therefore use $M=4$ as the default order for both formulations.

\subsection{Endpoint regularization}
\label{app:endpoint_regularization}

\begin{table}[t]
\centering
\caption{Effect of endpoint regularization on DT4D-H inter and short-term interpolation under setting (c).}
\vspace{1mm}
\label{tab:ablation-endpoint-losses}

\begingroup
\fontsize{8}{9.5}\selectfont
\setlength{\tabcolsep}{5pt}
\renewcommand{\arraystretch}{1.05}

\begin{adjustbox}{max width=\linewidth}
\begin{tabular}{lccccc}
\toprule
& \multicolumn{2}{c}{DT4D-H inter}
& \multicolumn{3}{c}{Interpolation setting (c)} \\
\cmidrule(lr){2-3}
\cmidrule(lr){4-6}
Variant
& \makecell{End. error\\$(\times 10^2)\downarrow$}
& \makecell{SA$_\sigma$\\$(\times 10)\downarrow$}
& \makecell{Strain\\$(\times 10^2)\downarrow$}
& Det. $\uparrow$
& Flip (\%) $\downarrow$ \\
\midrule
Full
& \textbf{4.5} & 0.39 & 1.43 & \textbf{0.91} & \textbf{0.0} \\
w/o $\mathcal L_{\mathrm{det}}$
& 8.2 & 1.29 & 2.18 & 0.62 & 5.3 \\
w/o $\mathcal L_{\mathrm{smooth}}$
& 6.9 & \textbf{0.26} & \textbf{1.29} & 0.82 & 4.4 \\
w/o both
& 8.5 & 1.19 & 3.98 & $-2.53$ & 7.0 \\
\bottomrule
\end{tabular}
\end{adjustbox}
\endgroup
\end{table}

Tab.~\ref{tab:ablation-endpoint-losses} examines the roles of determinant and smoothness regularization in the metric trend formulation.
On DT4D-H inter, removing either term increases endpoint error.
Removing $\mathcal L_{\mathrm{det}}$ also increases surface-area variation, whereas removing $\mathcal L_{\mathrm{smooth}}$ reduces it despite worse endpoint accuracy.
Lower surface-area variation alone therefore does not imply better interpolation quality.

We further evaluate deformation validity using the short-term per-pair protocol described in Appendix~\ref{app:datasets_protocols}.
Removing either regularizer introduces face flips in some pairs, while removing both also yields a negative mean minimum determinant.
The Chebyshev parameterization does not enforce positive determinants along the trajectory, and the determinant loss only penalizes deviations from unit determinant at $t=1$.

Although removing $\mathcal L_{\mathrm{smooth}}$ produces slightly lower strain, the full objective produces no face flips on the evaluated pairs.
These results support the complementary roles of the two endpoint regularizers.

\subsection{Representation design with temporal ARAP}
\label{app:ablation_representation_arap}

\begin{wraptable}{r}{0.48\linewidth}
\centering
\caption{Representation ablation with temporal ARAP on SMAL.}
\label{tab:ablation-representation-arap}

\begingroup
\fontsize{8}{9.5}\selectfont
\setlength{\tabcolsep}{4pt}
\renewcommand{\arraystretch}{1.05}

\begin{adjustbox}{max width=\linewidth}
\begin{tabular}{lcc}
\toprule
Representation
& \makecell{Geo. error\\$(\times 10^2)\downarrow$}
& AUC $\uparrow$ \\
\midrule
Vertex coefficients & 5.6 & 55.6 \\
Sampled Jacobians   & 3.5 & 68.9 \\
Endpoint Jacobian   & 7.4 & 61.4 \\
Ours + ARAP         & \textbf{2.6} & \textbf{75.0} \\
\bottomrule
\end{tabular}
\end{adjustbox}
\endgroup
\end{wraptable}

We repeat the representation ablation in Sec.~\ref{subsec:ablation} using temporal ARAP on SMAL.
As shown in Tab.~\ref{tab:ablation-representation-arap}, predicting only the endpoint Jacobian and linearly interpolating it yields a geodesic error of 7.4.
Predicting independent Jacobians at sampled times reduces the error to 3.5, but remains less accurate than the shared coefficient representation.
Replacing Jacobian trajectories with vertex displacement coefficients also increases the error despite retaining the Chebyshev basis.
These results are consistent with the representation ablation under the metric trend objective.

\subsection{Additional analysis of endpoint protection}
\label{app:endpoint_protection}

\begin{table}[t]
\centering

\begin{minipage}[t]{0.485\textwidth}
\vspace{0pt}
\centering
\caption{Endpoint protection across training stages.}
\vspace{1mm}
\label{tab:endpoint_drift_stages}

\begingroup
\fontsize{8}{9.5}\selectfont
\setlength{\tabcolsep}{3pt}
\renewcommand{\arraystretch}{1.05}

\begin{adjustbox}{max width=\linewidth}
\begin{tabular}{lccc}
\toprule
Step
& \makecell{Jacobian drift\\reduction $\uparrow$}
& \makecell{Vertex drift\\reduction $\uparrow$}
& \makecell{ARAP/drift\\ratio $\uparrow$} \\
\midrule
2k & 68.7\% & 68.9\% & $1.48\times$ \\
4k & 70.0\% & 78.8\% & $1.15\times$ \\
8k & 61.8\% & 79.2\% & $1.14\times$ \\
\bottomrule
\end{tabular}
\end{adjustbox}
\endgroup
\end{minipage}
\hfill
\begin{minipage}[t]{0.485\textwidth}
\vspace{0pt}
\centering
\caption{Effect of temporal ARAP weight on SMAL.}
\vspace{1mm}
\label{tab:ablation-arap-weight}

\begingroup
\fontsize{8}{9.5}\selectfont
\setlength{\tabcolsep}{3pt}
\renewcommand{\arraystretch}{1.05}

\begin{adjustbox}{max width=\linewidth}
\begin{tabular}{lccc}
\toprule
Setting
& $\lambda_{\mathrm{arap}}$
& \makecell{Geo. error\\$(\times 10^2)\downarrow$}
& AUC $\uparrow$ \\
\midrule
w/o ARAP    & $0$           & 4.4 & 61.7 \\
Unprojected & $\lambda_0$   & 3.2 & 72.0 \\
Unprojected & $\lambda_0/2$ & 2.9 & 73.3 \\
Ours + ARAP & $\lambda_0$   & \textbf{2.6} & \textbf{75.0} \\
\bottomrule
\end{tabular}
\end{adjustbox}
\endgroup
\end{minipage}
\end{table}

\paragraph{Endpoint interference across training stages.}
We evaluate isolated temporal ARAP updates at three training stages on 24 SMAL pairs.
Tab.~\ref{tab:endpoint_drift_stages} reports the reduction in endpoint Jacobian and centered vertex drift relative to the unprojected update.
The last column compares the ARAP reduction per unit endpoint Jacobian drift between the projected and unprojected updates.
Projection reduces both forms of endpoint drift across all three stages while reducing temporal ARAP for every evaluated pair.

\paragraph{Effect of temporal ARAP weight.}
We examine whether reducing the temporal ARAP weight can achieve a similar improvement without projection.
As shown in Tab.~\ref{tab:ablation-arap-weight}, halving the weight reduces the geodesic error from 3.2 to 2.9.
The projected variant achieves a lower error of 2.6 with the default weight $\lambda_0$.
This suggests that the benefit of projection is not solely due to weakening temporal regularization.

\subsection{Spectral branches and refinement}
\label{app:spectral_branches}

\begin{table}[t]
\centering
\caption{Shape matching with different spectral branches and test-time parameter refinement.}
\vspace{1mm}
\label{tab:app_branch_refinement}

\begingroup
\fontsize{8}{9.5}\selectfont
\setlength{\tabcolsep}{6pt}
\renewcommand{\arraystretch}{1.05}

\begin{adjustbox}{max width=\linewidth}
\begin{tabular}{llcccc}
\toprule
\multirow{2}{*}{Spectral branch}
& \multirow{2}{*}{Method}
& \multicolumn{2}{c}{w/o refinement}
& \multicolumn{2}{c}{w/ refinement} \\
\cmidrule(lr){3-4}
\cmidrule(lr){5-6}
& & SMAL & DT4D-H inter & SMAL & DT4D-H inter \\
\midrule
\multirow{3}{*}{ULRSSM~\cite{cao2023unsupervised}}
& Branch only & 7.1 & 4.7 & 3.9 & 4.1 \\
& + SMS & 4.4 & 4.0 & 3.7 & 3.7 \\
& + \oursAbbrv & \textbf{4.2} & \textbf{3.8} & \textbf{3.3} & \textbf{3.4} \\
\midrule
\multirow{3}{*}{HybridFMap~\cite{bastian2024hybrid}}
& Branch only & 5.2 & 3.9 & 3.3 & 3.5 \\
& + SMS & 4.8 & 3.7 & 3.4 & 3.5 \\
& + \oursAbbrv & \textbf{4.5} & \textbf{3.6} & \textbf{3.2} & \textbf{3.4} \\
\bottomrule
\end{tabular}
\end{adjustbox}
\endgroup
\end{table}

Tab.~\ref{tab:app_branch_refinement} compares standalone spectral matchers and their joint extensions with and without parameter refinement.
We evaluate the metric trend formulation using ULRSSM and HybridFMap as the spectral branch.
CheF achieves lower geodesic error than Spectral Meets Spatial with either branch in both refinement settings.

However, joint training with HybridFMap sometimes leads to degenerate solutions when trained from scratch.
For this branch, we first train the spectral component before jointly optimizing both branches.
We use ULRSSM as the default spectral branch in the main experiments.

\subsection{Matching on TOPKIDS}
\label{app:topkids}

\begin{wraptable}{r}{0.48\linewidth}
\centering
\caption{Shape matching results on TOPKIDS.}
\label{tab:app_topkids}

\begingroup
\fontsize{8}{8}\selectfont
\setlength{\tabcolsep}{4pt}
\renewcommand{\arraystretch}{1.05}

\begin{adjustbox}{max width=\linewidth}
\begin{tabular}{llc}
\toprule
Spectral branch & Method & \makecell{Geo. error\\$(\times 10^2)\downarrow$} \\
\midrule
\multirow{3}{*}{ULRSSM~\cite{cao2023unsupervised}}
& Branch only & 9.2 \\
& + SMS & 6.9 \\
& + \oursAbbrv & \textbf{5.7} \\
\midrule
\multirow{3}{*}{HybridFMap~\cite{bastian2024hybrid}}
& Branch only & 5.0 \\
& + SMS & \textbf{4.8} \\
& + \oursAbbrv & \textbf{4.8} \\
\bottomrule
\end{tabular}
\end{adjustbox}
\endgroup
\end{wraptable}

Tab.~\ref{tab:app_topkids} reports additional matching results on TOPKIDS using the metric trend formulation.
For this dataset, we first train the spectral branch, then train the interpolation branch and finally optimize both branches jointly.
CheF improves over both standalone spectral matchers.
Compared with Spectral Meets Spatial, CheF reduces the geodesic error from 6.9 to 5.7 with ULRSSM and achieves the same error of 4.8 with HybridFMap.
The improvement over the vertex displacement formulation thus depends on the choice of spectral branch.

\subsection{Computational efficiency}
\label{app:efficiency}

\begin{wraptable}{r}{0.48\linewidth}
\centering
\caption{Computational cost with seven queried time steps on an NVIDIA RTX A6000.}
\label{tab:efficiency}

\begingroup
\fontsize{8}{9.5}\selectfont
\setlength{\tabcolsep}{4pt}
\renewcommand{\arraystretch}{1.05}

\begin{adjustbox}{max width=\linewidth}
\begin{tabular}{lcc}
\toprule
Metric & SMS & \oursAbbrv \\
\midrule
Training memory & 20.37 GB & \textbf{2.55 GB} \\
Training time   & 1429 ms  & \textbf{551 ms} \\
Inference time  & 100 ms   & \textbf{88 ms} \\
\bottomrule
\end{tabular}
\end{adjustbox}
\endgroup
\end{wraptable}

Tab.~\ref{tab:efficiency} compares the metric trend formulation with Spectral Meets Spatial under the same preprocessing, batch size and hardware.
Both methods use ResnetECPos for their interpolation networks, with approximately 764k parameters for CheF and 755k for Spectral Meets Spatial.
CheF predicts the temporal coefficients once and reuses the source Poisson factorization across time queries.
Despite a similar number of parameters, CheF requires less training memory and achieves shorter training and inference times.
Inference timing includes trajectory evaluation and reconstruction.

\clearpage
\section{Additional qualitative results}
\label{app:additional_visualization}

\begin{figure}[ht]
    \centering
    \includegraphics[width=\linewidth]{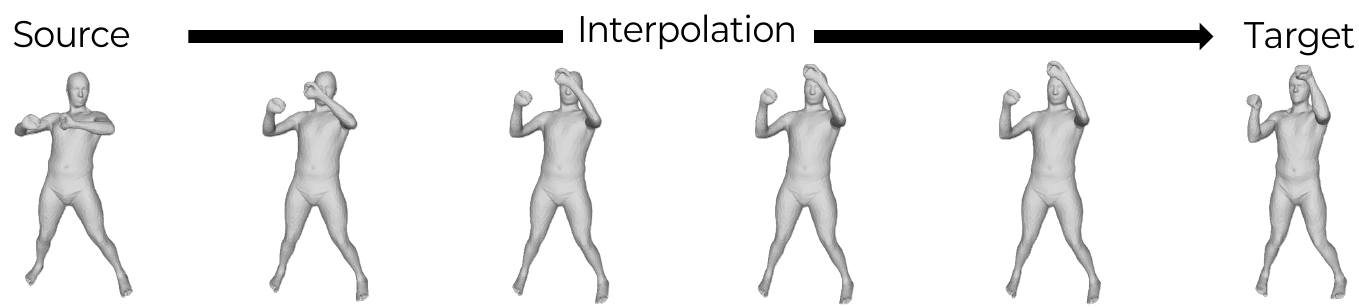}
    \caption{Shape interpolation on SCAPE.}
    \label{fig:additional_scape}
\end{figure}

\begin{figure}[ht]
    \centering
    \includegraphics[width=\linewidth]{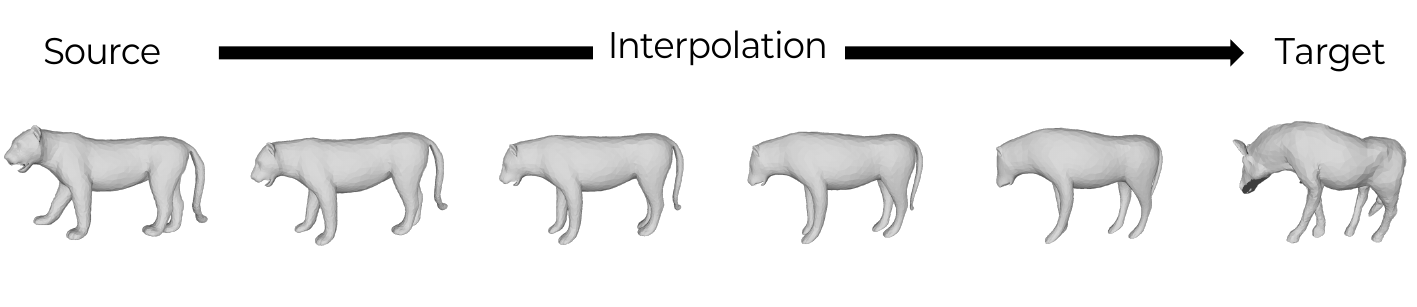}
    \caption{Shape interpolation on SMAL.}
    \label{fig:additional_smal}
\end{figure}

\begin{figure}[ht]
    \centering
    \includegraphics[width=\linewidth]{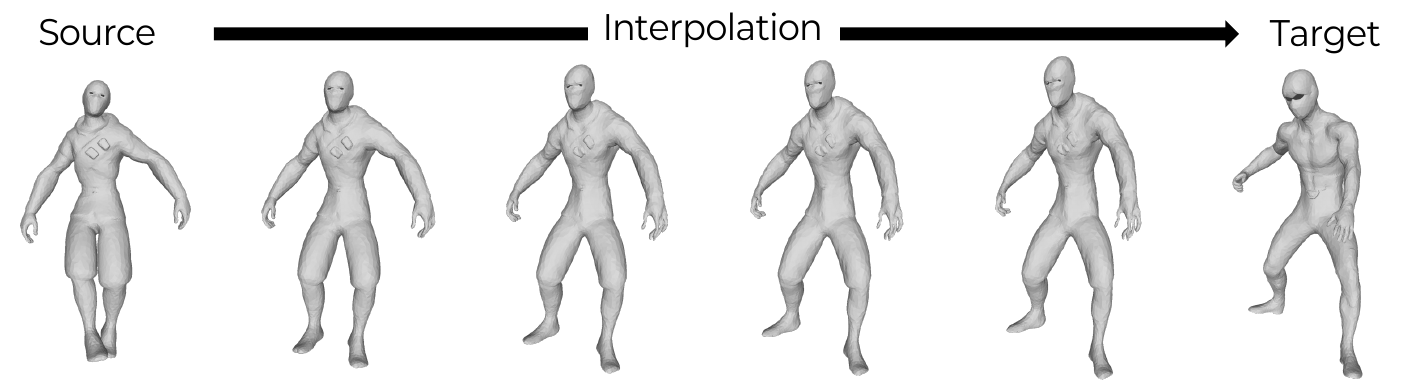}
    \caption{Shape interpolation on DT4D-H inter.}
    \label{fig:additional_dt4d}
\end{figure}

Figs.~\ref{fig:additional_scape}--\ref{fig:additional_dt4d} show additional interpolation results using the metric trend formulation on SCAPE, SMAL and DT4D-H inter.
For each pair, we visualize the source shape, four uniformly sampled intermediate shapes and the target shape.
The predicted trajectories illustrate gradual changes in pose and local geometry across near-isometric and non-isometric pairs.

\clearpage
\end{document}

%% file: math_commands.tex
\usepackage{amsmath,amsfonts,bm}

\def\eqref#1{equation~\ref{#1}}

\def\1{\bm{1}}

\DeclareMathAlphabet{\mathsfit}{\encodingdefault}{\sfdefault}{m}{sl}
\SetMathAlphabet{\mathsfit}{bold}{\encodingdefault}{\sfdefault}{bx}{n}

